\documentclass{tether}

\usepackage{url}
\usepackage{amsfonts}
\usepackage{microtype}
\usepackage{natbib}
\usepackage{enumitem}
\usepackage{multirow}
\usepackage{tabularx}

\newfontfamily\tethercaptionfamily{XCharter}[
    Extension=.otf,
    Numbers=Proportional,
    UprightFont=*-Roman,
    BoldFont=SharpGrotesk-SemiBold20,
    ItalicFont=*-Italic,
    BoldItalicFont=SharpGrotesk-SemiBoldItalic20,
    BoldFeatures={Path=SharpGrotesk/,Scale=0.92},
    BoldItalicFeatures={Path=SharpGrotesk/,Scale=0.92}
]
\makeatletter
\renewcommand\tether@paragraphfont{\displayfamily\fontsize{9.0}{11.5}\selectfont\bfseries}
\renewcommand\tether@captionfont{\tethercaptionfamily\normalsize}
\renewcommand\tether@labelfont{\tethercaptionfamily\normalsize\bfseries}
\makeatother

\newcommand{\cmark}{$\checkmark$}
\newcommand{\xmark}{$\times$}

\newtcolorbox{contributionbox}{
    tether card,
    top=7pt,
    bottom=7pt,
    before skip=8pt,
    after skip=8pt,
    before upper={\setlength\parskip{5.5pt plus 1pt}},
}

\title{CorticAll: A Universal Intracortical Decoder\\For Communication BCIs}

\author[1]{Michał Olak}
\author[1]{Margarida Sousa}
\author[1]{Tommaso Boccato}
\author[1]{Forough Habibollahi}
\author[1]{Moein Khajehnejad}
\author[1]{Francesco Jamal Sheiban}
\author[1]{Matteo Ferrante}

\affiliation[1]{Tether Evo}

\email{michal.olak@tether.io}

\hypersetup{
    citecolor=black,
    pdftitle={CorticAll: A Universal Intracortical Decoder For Communication BCIs},
    pdfauthor={Michał Olak, Margarida Sousa, Tommaso Boccato, Forough Habibollahi, Moein Khajehnejad, Francesco Jamal Sheiban, Matteo Ferrante}
}

\begin{document}

\begin{abstract}
Intracortical brain--computer interfaces (BCIs) for communication remain difficult to
scale across participants because their input is heterogeneous: individuals
differ in the number and placement of implanted arrays, and each channel samples a
distinct neural population. Decoders are therefore typically trained one participant
at a time, forgoing the benefits of pooled data. We introduce \textbf{CorticAll},
a multimodal intracortical decoder that accepts heterogeneous channel sets and
supports speech, handwriting, and typing decoding alongside cursor control. A shared
Channel Tokeniser processes each channel, Channel Identity embeddings preserve its
identity, and a cross-attention Channel Mixer maps any number of channels to a
fixed-size representation, enabling end-to-end training across datasets. Using
supervised training on 11 datasets from 7 participants, spanning 4 cortical regions and
4 modalities ($\approx$173\,h), a regime we term \emph{supervised-on-scale}, we study when additional data helps. Pooling datasets within a modality improves decoding, pooling across modalities
yields one model for all four at a modest, modality-dependent cost, and adapting
to an unseen participant requires calibration, with a participant-dependent benefit of
pretraining. Fine-tuning the pooled model gives lower error
than published results on 7 of 8 datasets with a comparator.
Latent-space analyses reveal substantial shared structure across modalities
and participants.
\end{abstract}

\maketitle

\section{Introduction}

\begin{figure}[h]
\includegraphics[width=0.94\textwidth]{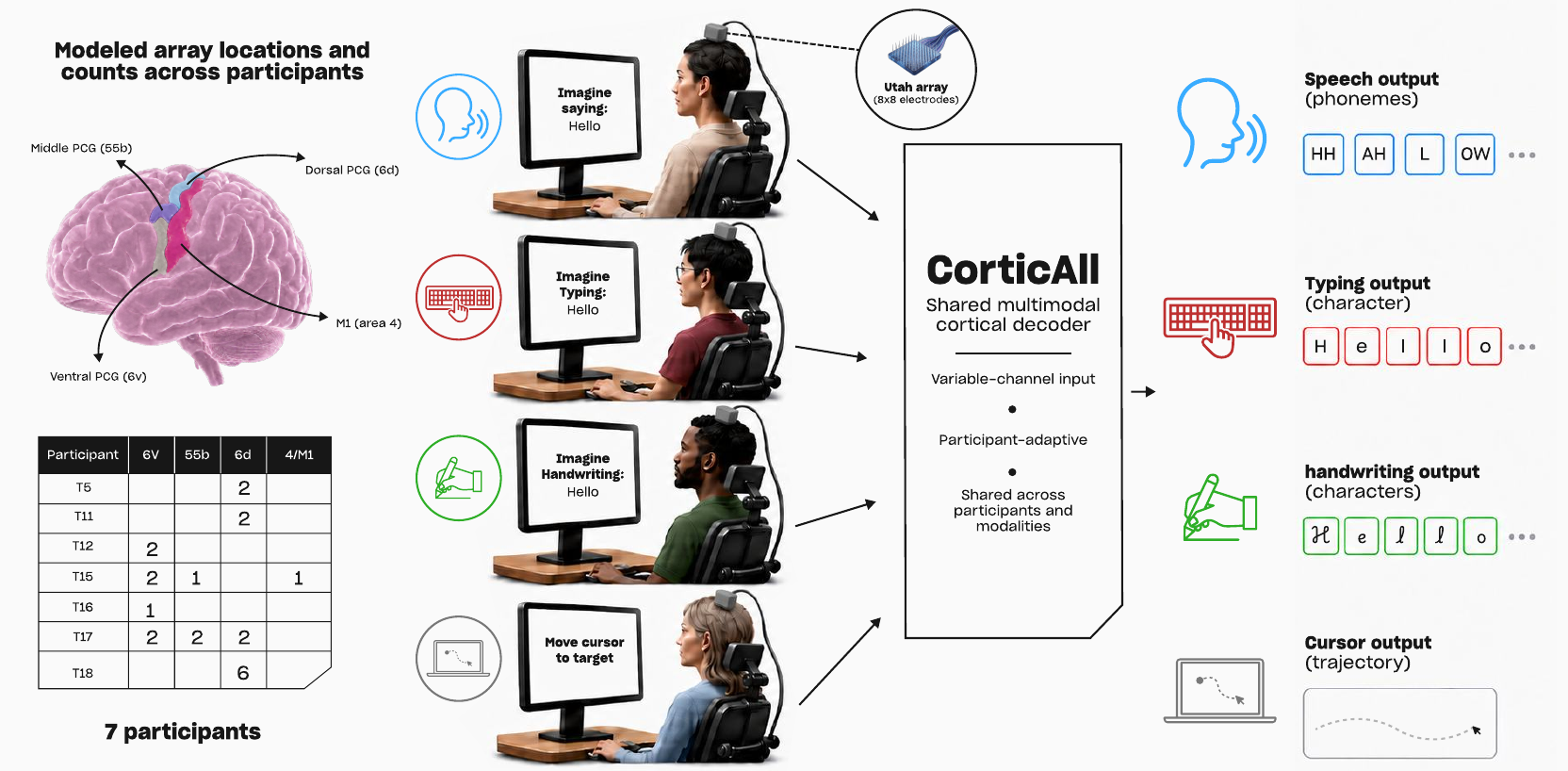}
\caption{\textbf{CorticAll: a single shared decoder for heterogeneous
intracortical inputs across four communication modalities.} Seven participants,
implanted with Utah microelectrode arrays spanning four cortical regions, attempt one of
four behaviours: speech, typing, handwriting, or cursor
control. CorticAll ingests participant-specific neural input with different array count and placement through a shared encoder and
decodes it with per-modality heads into phonemes (speech), characters (typing and
handwriting), or a 2-D cursor trajectory.}
\label{fig:teaser}
\end{figure}

Communication is fundamental to human life. We are a deeply social species, and the
ability to convey thoughts and intentions underpins almost every form of participation
in society; to lose it is to be cut off from that society. Yet
neurodegenerative disease, such as amyotrophic lateral sclerosis (ALS), and acute
injury, such as brainstem stroke or high spinal cord injury, can sever the pathway
from intact cognition to the muscles that would express it, in the extreme producing
locked-in syndrome: full awareness with no reliable means of communication \citep{lockedin_review}. Intracortical
brain--computer interfaces (BCIs) aim to reopen this channel by decoding intended
behaviour directly from cortical activity. Successive studies have steadily raised the
achievable throughput, from two-dimensional cursor control \citep{Kennedy1998}, through
attempted handwriting \citep{Willett2021} and self-paced bimanual typing \citep{Jude2026}, to attempted speech within limited \citep{Moses2021} and open vocabularies \citep{Willett2023}. Along the way the decoder itself has moved from linear readouts to deep sequence models, and has thereby inherited machine learning's defining constraint: performance is tightly
coupled to the quantity of training data \citep{kaplanScaling}, of which a single participant recorded over a
handful of sessions supplies relatively little.

A neighbouring field shows what lies past this bottleneck. Decoding text from intracortical signals is, in structure, an
instance of automatic speech recognition (ASR): a continuous input must be transcribed
into a sequence of discrete tokens without frame-level alignment between the
two. The architectures that dominate ASR, autoregressive encoder--decoders such as Whisper \citep{radford2023whisper} and encoders trained with
connectionist temporal classification (CTC) such as wav2vec2 \citep{wave2vec2}, accordingly recur
throughout neural speech decoding. The decisive ingredient behind both, however, was data, 680k hours of
transcribed speech for Whisper and roughly
50k hours of unlabelled audio for wav2vec2, and pooling at this scale was possible because the input is homogeneous: a one-dimensional waveform recorded anywhere can join the same corpus.

Intracortical recordings afford no such homogeneity. Each input
dimension is a channel sampling a distinct neural population, and channels are
mutually correlated, so the information available to a decoder lies both in each
channel's dynamics and in the co-activation of groups of channels
\citep{Panzeri2022, metaspeech}. Channel order therefore carries meaning, and this heterogeneity compounds across participants, who differ in the
number, type, and placement of their arrays. The field's prevailing answer is the \textbf{one-participant,
one-model} decoder, which sidesteps variable input dimensionality by construction but confines each decoder to one participant's data and
forgoes the data-scaling benefits documented for neural decoding
\citep{decodingthedecoder}.

Two lines of work have begun to move beyond this design. The first makes the model input itself flexible. POYO \citep{POYO} represents each recorded unit with a learned embedding and compresses a variable population into a fixed set of latents through cross-attention, a principle extended to multiple tasks and brain regions by POYO+ \citep{poyoplus} and to a recurrent backbone for real-time decoding by POSSM \citep{possm}. NDT3 \citep{ndt} obtains input flexibility more simply, by grouping channels into fixed-size patches without channel identity; its authors report that the resulting sensitivity to input ordering limits cross-subject transfer. These models already train across many datasets with behavioural supervision. POYO and NDT3, however, focus primarily on continuous motor decoding with time-aligned targets, whereas communication requires alignment-free decoding of variable-length symbol sequences, which POSSM demonstrates for speech in one participant. POYO's tokenisation further operates on individual spikes of identified units, while human intracortical datasets typically provide binned threshold crossings and spike-band power; POSSM has extended it to this format for a single dataset, and MOJO \citep{mojo} to ECoG for syllable classification. The benefit of this input flexibility for decoding human communication from data pooled across participants and modalities remains to be shown. The second line pools human communication data directly but gives every dataset or participant its own input stage. BIT \citep{crossspecies} pretrains a shared temporal Transformer across participants and species with dataset-specific read-in and read-out layers, and supervised cross-subject speech decoders use dataset-specific feature extractors \citep{crosssubject, brainwhisperer} or a learned per-user projection into a shared decoder \citep{Fogg2026}. In these models the component that interprets raw channels is trained on a single dataset, and supervised pooling has so far been limited to speech.

How such pooled models should be trained is a further open question. Multi-dataset neural models have mostly relied on self-supervised pretraining followed by fine-tuning \citep{NDT2, crossspecies} or on joint self-supervised and supervised objectives \citep{ndt, mojo}. Purely supervised pooling has received less attention for communication BCIs, yet recent speech studies report clear gains from it \citep{crosssubject, Fogg2026}. It also suits the available data: in public intracortical communication datasets, every trial was recorded while the participant attempted a cued sentence or movement, so each trial comes with a label. We therefore study supervised training at scale, hypothesising that behavioural targets shape a pooled representation around the functions a decoder must recover rather than around the statistics of the signal in general. We regard self-supervised and joint objectives as complementary and do not compare against them under matched conditions (a preliminary comparison that motivated our choice is in App.~\ref{app:ssl}).

We present \textbf{CorticAll}, a decoder designed to make such pooling scalable (Figure~\ref{fig:teaser}). CorticAll is \emph{universal} in a specific sense: it accepts intracortical recordings with any array placement and channel set (Utah arrays in all datasets used here) and serves the four major communication BCI modalities, speech, handwriting, typing, and cursor control, with a single set of weights, while a new participant still requires calibration. To achieve this, it adapts the identity-embedding and cross-attention principle of the POYO family to the binned, multi-feature format in which human intracortical data are released, and couples it with alignment-free CTC decoding. Every component that interprets raw channels is shared across the full corpus: adding a dataset to the training pool adds only one identity vector per electrode to the model, and all other weights are trained on all of the data.

We train CorticAll with supervised learning on 11 public datasets from 7 participants, spanning 4 cortical regions and 4 modalities ($\approx$173\,h), and refer to supervised training on such a pooled corpus as \textbf{supervised-on-scale}. With it we test three hypotheses about when additional data helps: first, that the benefit of pooling participants within a modality, previously reported for speech, extends to handwriting, typing, and cursor control; second, that pooling across modalities, which differ in effector, cortical region, and output vocabulary, adds further benefit; and third, that pretraining on other participants benefits a participant absent from it. We also examine whether the pooled model's latent space is shared or partitioned across modalities and participants.

\begin{contributionbox}
\textbf{Contributions.}
\begin{enumerate}[leftmargin=*, itemsep=1pt, topsep=3pt]

    \item \textbf{CorticAll}, an intracortical decoder for scalable pooling, which brings
    identity-embedding and cross-attention channel mixing to binned, multi-feature
    Utah-array recordings, adds per-channel temporal modelling before channels are
    combined, and shares its entire front-end across datasets, participants, and modalities.

    \item To our knowledge, the first decoder \textbf{trained jointly with supervision across
    communication modalities}, decoding attempted speech, handwriting, and typing as
    alignment-free symbol sequences alongside continuous cursor control from a single set of weights.

    \item \textbf{A study of when pooling helps}, spanning within-modality and
    cross-modal pooling, in-pool fine-tuning, and transfer to held-out participants across
    parameter subsets and target-data budgets.

    \item \textbf{State-of-the-art performance} on 7 of the 8 datasets with published baselines (for 5 the advantage is robust to resampling of the validation trials), together with latent-space analyses showing substantial structure shared across modalities and participants.
\end{enumerate}
\end{contributionbox}

\section{Methods}

\subsection{Data}
\label{sec:data}

We aggregate the major publicly released human intracortical datasets recorded with
microelectrode (Utah) arrays while participants with paralysis attempted to speak, write, or type, or controlled a computer cursor. The resulting corpus spans \textbf{11 datasets from 7 participants,
4 cortical regions, and 4 modalities}, totalling $\approx$103{,}000 trials and $\approx$173\,h of recording
(Table~\ref{tab:datasets}). Each source dataset provides up to two binned features per channel:
\textbf{spike count}, the number of voltage threshold crossings per bin, and
\textbf{spike-band power}, the mean squared voltage after high-pass filtering at 250\,Hz. We resample all recordings to a common bin width of 20\,ms and z-score each feature per session. Dataset-specific preprocessing and train/validation splits, including their correspondence to the splits of the original studies, are given in App.~\ref{sec:data_appendix}.

\paragraph{Decoding targets.}
The ultimate goal is to restore communication, whose natural unit is the word. The
signals recorded from implanted cortex, however, reflect predominantly
\emph{sub-lexical} structure. This is clearest in speech motor cortex, where
population activity is organised around articulatory--gestural rather than
lexical--semantic features \citep{bouchard2013} and encodes measured articulator
kinematics more strongly than higher-level identity \citep{conant2018}.
Phonemes, not words, are therefore the unit most directly tied to this
articulatory code and the appropriate target for speech. For handwriting and typing
the behaviour is character-level by construction: participants attempted to write
individual letters, or typed character by character. With these targets we optimise for the most direct neural readout rather than for the accuracy of the final word-level output. Sentence labels are lowercased, then: for \textbf{speech}, punctuation is stripped and words are mapped to the 39-symbol ARPAbet phoneme inventory plus an inter-word
\texttt{SIL} token; for \textbf{typing}, the 26 letters plus an
inter-word token and the punctuation \texttt{,\,?\,.}; and for \textbf{handwriting},
the typing set augmented with the apostrophe. For \textbf{cursor} control the datasets were recorded during online control, in which the decoded cursor trajectory is the only recorded movement signal, so we use these trajectories as a per-timestep 2-D velocity target. This is a proxy for intention, included to test whether continuous control can share weights with sequence decoding.

\subsection{Model}
\label{sec:model}

\begin{figure}[h]
\includegraphics[width=0.86\textwidth]{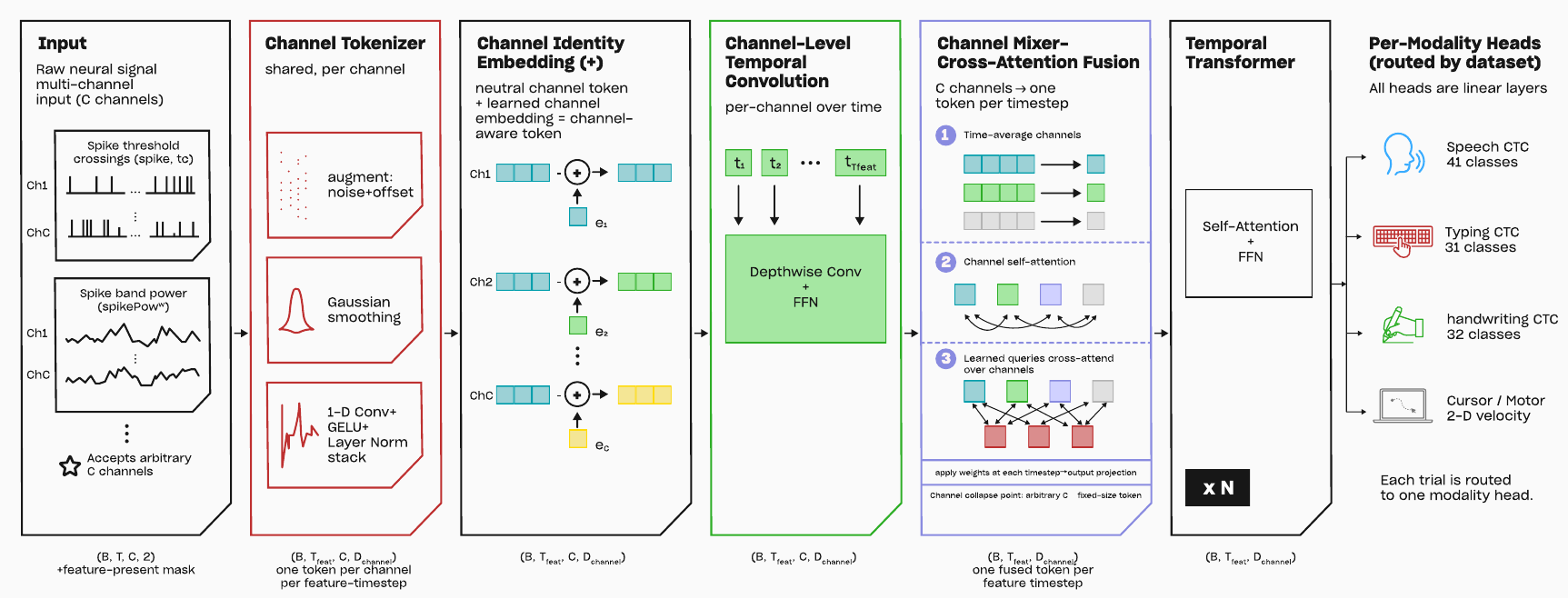}
\caption{\textbf{Overview of the CorticAll architecture.} Per-channel representations are combined into a fixed-size sequence, temporally
modeled, and routed to modality-specific decoding heads.}
\label{fig:arch}
\end{figure}

We view intracortical decoding as two coupled problems: a \textbf{spatial} problem, concerning what each channel represents and how channels interact, and a \textbf{temporal} problem, concerning how activity over time encodes behaviour. Existing multi-dataset decoders for communication solve the spatial problem separately for each dataset or participant, through per-session input layers \citep{Willett2023, card}, per-dataset projections \citep{crossspecies, crosssubject}, or per-user projections \citep{Fogg2026}, and share only the temporal model. CorticAll instead learns a single spatial solution across the whole corpus, with a Channel Tokeniser, Channel Identity embeddings, and a cross-attention Channel Mixer, followed by a Temporal Transformer with modality-specific heads (Fig.~\ref{fig:arch}; hyperparameters in App.~\ref{app:arch}, ablations in App.~\ref{sec:ablations}, qualitative examples in App.~\ref{app:examples}).

\paragraph{Channel Tokeniser.}
The Channel Tokeniser processes each channel independently, with the same weights for every channel of every dataset. A learned
mask token substitutes for any feature absent from a dataset. A stack of strided 1-D convolutions with GELU nonlinearities and normalisation
then emits one channel token every 80\,ms. Because it is shared, the Tokeniser learns a general encoding of per-channel neural features from the
full training pool, unlike the dataset-specific feature extractors of prior multi-dataset systems.

\paragraph{Channel Identity Embedding.}
Each channel token receives a learnable Channel Identity embedding,
added element-wise, which provides a persistent representation of the electrode that produced it. The principle follows the unit embeddings of POYO \citep{POYO}, applied here to array electrodes rather than sorted units. These embeddings are the only dataset-specific parameters in the model.

\paragraph{Channel Mixer.}
Each channel is first contextualised independently over time by a depthwise
temporal convolution and feed-forward block. The resulting per-channel sequences are
time-averaged into one vector per channel and contextualised across channels by a three-layer Transformer encoder. Eight
learnable queries then cross-attend over the channel vectors, each defining a
softmax weighting over channels; the resulting per-query pooled representations
are concatenated and projected into a single token per timestep. The mixing thus adapts to
which channels are present and how active they are, while the output
dimensionality is independent of the channel count. The design adopts the latent cross-attention of the POYO family \citep{POYO, poyoplus}, with two departures suited to binned array data: channels are contextualised over time before mixing, and the mixing weights are computed once per trial and applied at every timestep, preserving the time base required for CTC decoding.

\paragraph{Temporal Transformer and decoding heads.}
The fused sequence is processed by the Temporal Transformer of \citet{bit}, a Transformer encoder
with relative learnable positional encodings and temporal masking that underpins current state-of-the-art speech decoding
\citep{crossspecies}. We retain its stack and hyperparameters, replacing only its
dataset-specific patch embedder with the shared front-end described above.
Each trial is routed to a linear head for its modality, shared across all participants of that modality. The model is non-causal: the Temporal Transformer attends bidirectionally, the mixing weights use the whole trial, and features are normalised per session. We therefore evaluate offline, as do the full-utterance decoders we compare against.

\subsection{Training and evaluation}
\label{sec:training}

\paragraph{Objective and optimisation.}
CorticAll is trained end-to-end with a supervised objective that sums the active
modality losses, using CTC \citep{CTC} for speech, handwriting, and typing and
masked Huber loss on 2-D cursor velocity. During mixed-modality training, each
head's loss is normalised by an exponential moving average of its recent magnitude
before applying its fixed weight. We optimise with AdamW using linear warmup followed by cosine
decay (App.~\ref{sec:hyperparameters}).

\paragraph{Training regimes.}
We study pooling through five regimes that differ in training pool and initialisation:

\begin{contributionbox}
\begin{enumerate}[leftmargin=*, itemsep=1pt, topsep=3pt]
    \item \textbf{Single-dataset (from scratch).} The prevailing one-participant, one-model baseline.
    \item \textbf{Within-modality pooling (from scratch).} Joint
    training on all datasets of one modality, isolating the effect of cross-participant data.
    \item \textbf{All-modality pooling (from scratch).} Joint training on all
    datasets of all four modalities, testing whether cross-modal data adds further benefit.
    \item \textbf{In-pool fine-tuning.} Initialise from a regime 2 or 3 model and continue training on a single target dataset that was part of the pool.
    \item \textbf{Leave-one-participant-out (LOPO) fine-tuning.} Train a speech-only model on every speech dataset
    \emph{except} those of one participant, then fine-tune on one of that participant's datasets, whose channel embeddings are newly initialised. Limited to speech due to compute demand.
\end{enumerate}
\end{contributionbox}

Because a held-out participant's channels are new to the model, we also compare which parameters adapt during LOPO fine-tuning: the identity embeddings only, the spatial front-end with the Temporal Transformer frozen, or all parameters. We further fine-tune on nested subsets of each target's training data, ranging from 5 minutes to 8 hours, each compared with training from scratch on the same subset (App.~\ref{app:transfer}).

\paragraph{Metrics and statistical evaluation.}
We report pooled error rate, computed as total Levenshtein edits divided by total
reference length, giving phoneme error rate (PER) for speech and character error
rate (CER) for handwriting and typing, and velocity
$R^2$ for cursor control. We decode greedily and compare against published results obtained without language-model rescoring. All metrics are computed on each dataset's validation split using the \emph{final} checkpoint of every run, so that no checkpoint is selected on the data used for reporting, and each trial is scored individually. Confidence intervals come from a bootstrap over validation trials, paired on identical trials when two regimes are compared (App.~\ref{app:eval}).

\section{Results}
\label{sec:results}

\paragraph{Pooling within a modality improves decoding.}
Training jointly on datasets within a modality improves over the
single-dataset baseline for all three discrete modalities (Table~\ref{tab:results}), lowering the weighted-mean error from
$14.2$ to $12.8$ PER for speech, from $12.6$ to $10.8$ CER for handwriting, and from $17.5$ to $15.5$ CER for typing.
The gains span modalities and are largest where a dataset has little data of its own: from small datasets such as Kunz~T12 speech ($26.9$ to $16.8$) and Jude~T18 handwriting ($9.1$ to $2.3$), through medium-sized ones such as Jude~T17 typing ($30.5$ to $26.2$), Jude speech ($35.0$ to $25.0$), and Wairagkar speech ($12.7$ to $3.8$). The two largest speech datasets, which already have ample data, change little (Card $8.6$ to $8.0$, Willett $14.6$ to $14.8$). Part of the gain comes from a participant's other datasets in the pool rather than from other participants (App.~\ref{app:transfer}). Two exceptions remain. Kunz~T16, the smallest speech dataset, is worse under speech-only pooling ($24.2$ to $33.0$), and cursor decoding does not benefit on average:
Wilson and Karpowicz are best when trained individually, while Singer-Clark, whose single-dataset training varies strongly across seeds, improves under pooling
($R^2$ $0.79$ to $0.91$).

\begin{table}[t]
\caption{Decoding accuracy across datasets and training regimes at the final checkpoint. Cells report the
mean $\pm$ standard deviation (SD) across three seeds. Speech is
scored by phoneme error rate (PER, \%), handwriting and typing by character error rate
(CER, \%), cursor by velocity $R^2$. Columns follow regimes 1 to 4 of
Section~\ref{sec:training}. Italic rows report the per-modality mean weighted by validation trial count. Bootstrap confidence intervals and best-checkpoint results are in App.~\ref{app:eval}.}
\label{tab:results}
\tablebox{%
\begin{tabular}{ll rrr rr r}
\toprule
 & & \multicolumn{3}{c}{\textbf{From scratch}} & \multicolumn{2}{c}{\textbf{In-pool fine-tuned from}} & \\
\cmidrule(lr){3-5}\cmidrule(lr){6-7}
\textbf{Dataset} & \textbf{Subj.} & Single & Within-mod. & All-mod. & Within-mod. & All-mod. & \textbf{SOTA} \\
\midrule
\multicolumn{8}{@{}l}{\textit{Speech, PER (\%)}} \\
Card       & T15 & 8.6\,{\scriptsize$\pm$\,0.5} & 8.0\,{\scriptsize$\pm$\,0.3} & 9.0\,{\scriptsize$\pm$\,1.0} & \textbf{7.0}\,{\scriptsize$\pm$\,0.3} & 7.6\,{\scriptsize$\pm$\,0.7} & 7.1$^{1}$ \\
Willett    & T12 & 14.6\,{\scriptsize$\pm$\,0.3} & 14.8\,{\scriptsize$\pm$\,0.5} & 16.7\,{\scriptsize$\pm$\,1.7} & \textbf{13.7}\,{\scriptsize$\pm$\,0.2} & 14.9\,{\scriptsize$\pm$\,0.4} & 14.4$^{1}$ \\
Kunz & T12 & 26.9\,{\scriptsize$\pm$\,3.5} & 16.8\,{\scriptsize$\pm$\,0.3} & 15.9\,{\scriptsize$\pm$\,1.4} & 17.6\,{\scriptsize$\pm$\,1.2} & \textbf{13.9}\,{\scriptsize$\pm$\,1.1} & 18.1$^{1}$ \\
Kunz & T15 & 27.0\,{\scriptsize$\pm$\,4.3} & 17.4\,{\scriptsize$\pm$\,1.2} & 16.5\,{\scriptsize$\pm$\,3.9} & \textbf{13.6}\,{\scriptsize$\pm$\,1.6} & 15.6\,{\scriptsize$\pm$\,1.4} & 17.9$^{1}$ \\
Kunz & T16 & 24.2\,{\scriptsize$\pm$\,2.1} & 33.0\,{\scriptsize$\pm$\,3.3} & 24.3\,{\scriptsize$\pm$\,4.0} & 25.9\,{\scriptsize$\pm$\,2.7} & \textbf{21.8}\,{\scriptsize$\pm$\,2.8} & \textit{25.4}$^{\ast}$ \\
Kunz & T17 & 35.9\,{\scriptsize$\pm$\,7.5}$^{\dagger}$ & 32.1\,{\scriptsize$\pm$\,0.8} & 34.9\,{\scriptsize$\pm$\,2.0} & \textbf{30.4}\,{\scriptsize$\pm$\,0.3} & 31.9\,{\scriptsize$\pm$\,1.4} & \textit{34.6}$^{\ast}$ \\
Jude       & T17 & 35.0\,{\scriptsize$\pm$\,2.0} & \textbf{25.0}\,{\scriptsize$\pm$\,1.2} & 27.1\,{\scriptsize$\pm$\,4.2} & 25.5\,{\scriptsize$\pm$\,0.5} & 25.6\,{\scriptsize$\pm$\,1.1} & 34.0$^{2}$ \\
Wairagkar  & T15 & 12.7\,{\scriptsize$\pm$\,0.8} & \textbf{3.8}\,{\scriptsize$\pm$\,0.1} & 4.7\,{\scriptsize$\pm$\,1.5} & 4.1\,{\scriptsize$\pm$\,1.1} & 4.2\,{\scriptsize$\pm$\,1.3} & 7.0$^{3}$ \\
\cmidrule(lr){1-8}
\multicolumn{2}{@{}l}{\textit{Weighted mean}} & \textit{14.2}\,{\scriptsize$\pm$\,0.6} & \textit{12.8}\,{\scriptsize$\pm$\,0.4} & \textit{14.0}\,{\scriptsize$\pm$\,1.3} & \textbf{\textit{11.8}}\,{\scriptsize$\pm$\,0.2} & \textit{12.4}\,{\scriptsize$\pm$\,0.4} & -- \\
\midrule
\multicolumn{8}{@{}l}{\textit{Handwriting, CER (\%)}} \\
Willett    & T5  & 8.3\,{\scriptsize$\pm$\,0.3} & 7.1\,{\scriptsize$\pm$\,0.4} & 8.0\,{\scriptsize$\pm$\,0.4} & 7.2\,{\scriptsize$\pm$\,0.3} & 7.2\,{\scriptsize$\pm$\,0.2} & \textbf{5.4}$^{4}$ \\
Fan        & T5  & 18.0\,{\scriptsize$\pm$\,2.5} & 16.1\,{\scriptsize$\pm$\,1.3} & 18.3\,{\scriptsize$\pm$\,2.3} & 15.8\,{\scriptsize$\pm$\,0.6} & \textbf{14.9}\,{\scriptsize$\pm$\,1.6} & 19.2$^{5}$ \\
Jude       & T18 & 9.1\,{\scriptsize$\pm$\,1.3} & 2.3\,{\scriptsize$\pm$\,0.3} & 3.6\,{\scriptsize$\pm$\,1.0} & 2.3\,{\scriptsize$\pm$\,0.1} & 2.3\,{\scriptsize$\pm$\,0.2} & \textit{2.0}$^{\ast}$ \\
\cmidrule(lr){1-8}
\multicolumn{2}{@{}l}{\textit{Weighted mean}} & \textit{12.6}\,{\scriptsize$\pm$\,1.2} & \textit{10.8}\,{\scriptsize$\pm$\,0.8} & \textit{12.3}\,{\scriptsize$\pm$\,1.1} & \textit{10.7}\,{\scriptsize$\pm$\,0.4} & \textbf{\textit{10.3}}\,{\scriptsize$\pm$\,0.7} & -- \\
\midrule
\multicolumn{8}{@{}l}{\textit{Typing, CER (\%)}} \\
Jude       & T17 & 30.5\,{\scriptsize$\pm$\,1.3} & 26.2\,{\scriptsize$\pm$\,0.6} & 24.9\,{\scriptsize$\pm$\,5.0} & 25.3\,{\scriptsize$\pm$\,0.7} & \textbf{23.0}\,{\scriptsize$\pm$\,4.0} & 27.9$^{6}$ \\
Jude       & T18 & 6.5\,{\scriptsize$\pm$\,0.3} & 6.3\,{\scriptsize$\pm$\,0.2} & 5.4\,{\scriptsize$\pm$\,0.5} & 6.0\,{\scriptsize$\pm$\,0.1} & \textbf{4.7}\,{\scriptsize$\pm$\,0.4} & 8.1$^{6}$ \\
\cmidrule(lr){1-8}
\multicolumn{2}{@{}l}{\textit{Weighted mean}} & \textit{17.5}\,{\scriptsize$\pm$\,0.7} & \textit{15.5}\,{\scriptsize$\pm$\,0.2} & \textit{14.4}\,{\scriptsize$\pm$\,2.6} & \textit{14.9}\,{\scriptsize$\pm$\,0.4} & \textbf{\textit{13.1}}\,{\scriptsize$\pm$\,2.0} & -- \\
\midrule
\multicolumn{8}{@{}l}{\textit{Cursor, velocity $R^2$ (higher is better)}} \\
Singer-Clark & T15 & 0.79\,{\scriptsize$\pm$\,0.108} & 0.91\,{\scriptsize$\pm$\,0.003} & 0.89\,{\scriptsize$\pm$\,0.002} & 0.92\,{\scriptsize$\pm$\,0.005} & \textbf{0.93}\,{\scriptsize$\pm$\,0.009} & -- \\
Wilson       & T5  & \textbf{0.64}\,{\scriptsize$\pm$\,0.008} & 0.59\,{\scriptsize$\pm$\,0.024} & 0.56\,{\scriptsize$\pm$\,0.019} & 0.61\,{\scriptsize$\pm$\,0.018} & 0.62\,{\scriptsize$\pm$\,0.004} & -- \\
Karpowicz    & T11 & \textbf{0.80}\,{\scriptsize$\pm$\,0.011} & 0.74\,{\scriptsize$\pm$\,0.011} & 0.58\,{\scriptsize$\pm$\,0.113} & 0.75\,{\scriptsize$\pm$\,0.037} & 0.71\,{\scriptsize$\pm$\,0.033} & -- \\
\cmidrule(lr){1-8}
\multicolumn{2}{@{}l}{\textit{Weighted mean}} & \textbf{\textit{0.64}}\,{\scriptsize$\pm$\,0.010} & \textit{0.60}\,{\scriptsize$\pm$\,0.024} & \textit{0.57}\,{\scriptsize$\pm$\,0.018} & \textit{0.62}\,{\scriptsize$\pm$\,0.018} & \textit{0.63}\,{\scriptsize$\pm$\,0.004} & -- \\
\bottomrule
\end{tabular}%
}

{\footnotesize $^{1}$\,BIT-All \citep{crossspecies}; $^{2}$\,\citep{JudeSpeech2026}; $^{3}$\,\citep{WairagkarSpeech2026}; $^{4}$\,\citep{Willett2021}; $^{5}$\,\citep{FanHandwriting2023}; $^{6}$\,\citep{Jude2026}. $^{\ast}$No published baseline: internal baseline with a BIT-style dataset-specific front-end in our pipeline, single seed (App.~\ref{app:baselines}). $^{\dagger}$Trained without input augmentation to stabilise training. Cursor targets are each source study's decoded trajectories, so no external comparator applies.}
\end{table}

\begin{figure}[t]
\includegraphics[width=\textwidth]{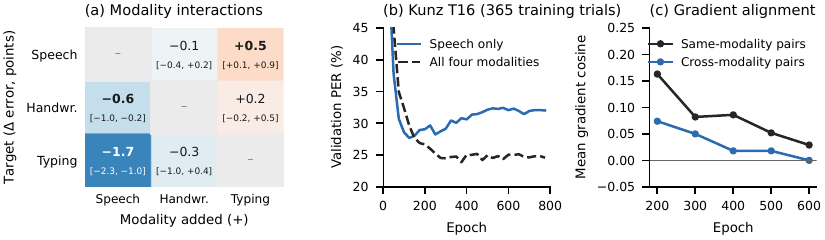}
\caption{\textbf{Multimodal training.} (a) Change in error when one modality is added to training, relative to the within-modality model of the target modality (one run per pair against three reference seeds; brackets, 95\% bootstrap interval; bold, interval excludes zero). (b) Kunz~T16 validation PER during training (mean of three seeds). (c) Mean cosine between per-dataset gradients on shared parameters during all-modality training, for dataset pairs within and across modalities.}
\label{fig:multimodal}
\end{figure}

\paragraph{One model across four modalities.}
Pooling all four modalities changes error modestly and in modality-dependent directions: relative to within-modality pooling, the weighted-mean speech PER rises from $12.8$ to $14.0$ and handwriting CER from $10.8$ to $12.3$, typing CER falls from $15.5$ to $14.4$, and cursor $R^2$ changes from $0.60$ to $0.57$ (Table~\ref{tab:results}). Among speech datasets, the costs fall on the largest (Card, Willett), whereas the smallest, Kunz~T16, improves by $8.6$ points. To see which modalities help or hinder each other, we trained models on pairs of the discrete modalities (Figure~\ref{fig:multimodal}a; App.~\ref{app:multimodal}). The interactions are asymmetric: co-training with speech, the largest modality, lowers typing error by $1.7$ points, while the other pairings change error by less than about $0.6$ points. This pattern mirrors multilingual machine translation, where sharing one model helps low-resource languages at a small cost to high-resource ones \citep{arivazhagan2019massively}. Co-training helps most as a regulariser: trained on speech alone, the model memorises the 365 Kunz~T16 training trials and its validation error rises by $5.4$ points after its minimum, a rise that multimodal training largely prevents (Figure~\ref{fig:multimodal}b). The costs do not reflect conflicting objectives. If two modalities pulled the shared weights in opposing directions, the gradients of their losses would point away from each other; instead they are positively aligned early in training and become unrelated later, without sustained opposition (Figure~\ref{fig:multimodal}c).

\paragraph{In-pool fine-tuning yields the strongest target performance.}
Fine-tuning a pooled model on a dataset from its pool improves the weighted mean for every discrete modality. The preferred initialisation differs by modality:
within-modality pooling is the better starting point for speech ($11.8$ vs.\ $12.4$ PER), whereas all-modality
pooling is better for handwriting ($10.3$ vs.\ $10.7$ CER) and typing ($13.1$ vs.\ $14.9$ CER), so the multimodal model is a useful initialisation even for a single target modality.
Across the eight source datasets with a published comparator (multi-participant releases counted once), CorticAll achieves a numerically lower mean error than the published result on seven. The improvements span datasets of different scales, from Kunz~T15 speech ($13.6$ vs.\ $17.9$ PER) and Jude~T17 typing ($23.0$ vs.\ $27.9$ CER) to Willett~T12 speech ($13.7$ vs.\ $14.4$ PER). For five of the seven the advantage is robust to resampling of the validation trials, while for Card and Willett speech the difference lies within our bootstrap interval (App.~\ref{app:eval}). The exception is Willett~T5 handwriting
($7.1$ vs.\ $5.4$ CER), whose baseline relied on substantial character-level
synthetic data augmentation. On the three discrete datasets without a published comparator, CorticAll is better than or comparable to an internal baseline with dataset-specific front-ends (App.~\ref{app:baselines}).

\paragraph{Transfer to unseen participants requires calibration.}
The gains above concern datasets that were part of the pretraining pool. For a participant absent from pretraining the model has no channel embeddings, so some labelled data from that participant is always needed; we ask how much, and which parameters must adapt. We fine-tune models pretrained without the target participant (LOPO) and compare them with training from scratch. Zero-shot, nothing is decoded: the pretrained models emit fluent phoneme strings unrelated to the trial (App.~\ref{app:transfer}). Learning only the new channel embeddings gives weak decoding on Card, Wairagkar, and Kunz~T17 and none elsewhere, adapting the spatial front-end restores decoding on every dataset, and fine-tuning all parameters after an embedding warm-up is the most robust (Table~\ref{tab:lopo}). At full target data, fine-tuning is better than training from scratch on Wairagkar ($-4.5$ PER), Jude ($-2.8$), indistinguishable on Kunz~T15 and T17, and worse on Card ($+0.8$) and on every T12 and T16 dataset ($+2.8$ to $+7.7$).

\begin{table}[t]
\caption{PER (\%) after LOPO fine-tuning on the full training split, by trained parameters, against training from scratch (final checkpoints; fine-tuning: two seeds on Kunz, one elsewhere; from scratch: three seeds). Zero-shot PER is 79 to 88\% (Kunz~T17: 195\%). $\Delta$ with 95\% paired bootstrap interval. $^{\dagger}$Trained without input augmentation to stabilise training. The recipe was selected on the Kunz columns only.}
\label{tab:lopo}
\tablebox{%
\begin{tabular}{l ccc cc c cc}
\toprule
 & \multicolumn{3}{c}{\textbf{T15}} & \multicolumn{2}{c}{\textbf{T12}} & \textbf{T16} & \multicolumn{2}{c}{\textbf{T17}} \\
\cmidrule(lr){2-4}\cmidrule(lr){5-6}\cmidrule(lr){7-7}\cmidrule(lr){8-9}
\textbf{Trained parameters} & Card & Wairagkar & Kunz & Willett & Kunz & Kunz & Jude & Kunz \\
\midrule
Embeddings only (8--33k) & 66.6 & 66.7 & 81.8 & 79.4 & 92.1 & 80.4 & 94.4 & 60.7 \\
Front-end (1.3M)         & 13.5 & 12.1 & 25.7 & 26.4 & 48.0 & 31.0 & 35.6 & 32.4 \\
All (14.1M)              & 9.5  & 8.3  & 30.4 & 17.3 & 34.7 & 31.7 & 32.2 & 33.5 \\
From scratch (14.1M)     & 8.6  & 12.7 & 27.0 & 14.6 & 26.9 & 24.2 & 35.0 & 35.9$^{\dagger}$ \\
\midrule
$\Delta$ All $-$ scratch & $+0.8$ & $-4.5$ & $+3.3$ & $+2.8$ & $+7.7$ & $+7.5$ & $-2.8$ & $-2.4$ \\
{\footnotesize 95\% interval} & {\footnotesize [0.6, 1.1]} & {\footnotesize [$-$5.9, $-$2.9]} & {\footnotesize [$-$2.0, 9.4]} & {\footnotesize [2.3, 3.2]} & {\footnotesize [4.2, 11.1]} & {\footnotesize [4.0, 11.0]} & {\footnotesize [$-$5.4, $-$0.3]} & {\footnotesize [$-$7.8, 4.8]} \\
\bottomrule
\end{tabular}%
}
\end{table}

\begin{figure}[t]
\includegraphics[width=\textwidth]{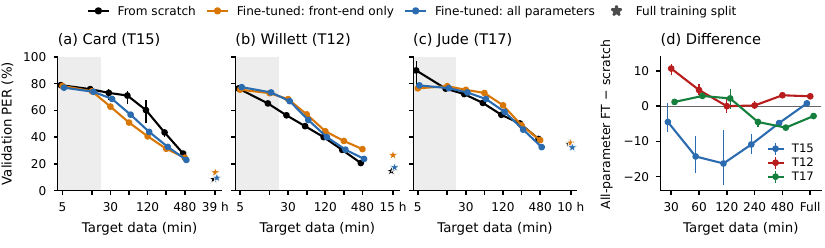}
\caption{\textbf{Data efficiency of LOPO fine-tuning.} (a--c) Validation PER against minutes of target training data for the largest dataset of three participants (mean and range of three seeds up to 240 minutes, one seed at 480 minutes; stars, full split; shaded, budgets at which no regime decodes). (d) All-parameter fine-tuning minus training from scratch on identical subsets; negative values favour pretraining.}
\label{fig:transfer}
\end{figure}

With less target data, the effect depends strongly on the participant (Figure~\ref{fig:transfer}). No regime decodes from 5 to 15 minutes. For T15, fine-tuning on $N$ minutes matches training from scratch on about $1.5$ to $2.4N$ minutes between 30 minutes and 8 hours, and makes training far less seed-sensitive. For T12, it costs data below 2 hours and ties at 2 to 4 hours. For T17, it costs data up to 2 hours and helps from 4 hours onward, consistently across seeds and held-out sessions. Both regimes fit their training data almost perfectly, so these differences concern generalisation, and the benefit is largest where training from scratch generalises worst (App.~\ref{app:transfer}). For a new participant, decoding therefore rises above chance only from 30 to 60 minutes of labelled speech, and whether pretraining then saves data depends on the participant.

\subsection{Shared latent structure across modalities}
\label{sec:latent}

\begin{figure}[h]
\includegraphics[width=0.93\textwidth]{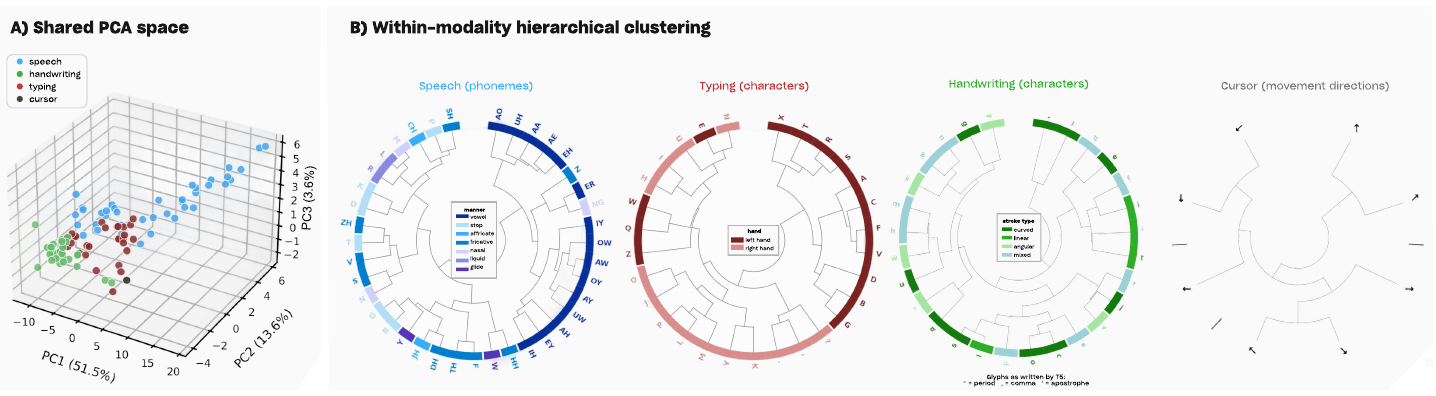}
\caption{\textbf{Shared latent geometry and hierarchical structure of decoding
primitives.} (a) Mean latent representation of each primitive, projected onto the top three
principal components of CorticAll's multimodal latent activity. (b) Per-modality radial dendrograms (Ward clustering in the shared PC
space), each computed on that
modality's primitives and coloured by a category the model never sees during
training: manner of articulation (speech), typing hand, stroke type (handwriting), and
movement direction
(cursor).}
\label{fig:latent}
\end{figure}

\paragraph{Latent geometry reflects how multi-modal primitives are produced.}
To understand how a single model represents four modalities, we analyse the model trained from scratch on all modalities, using the 384-dimensional output of its final Temporal Transformer layer on the validation split (one seed). Neural activity is
segmented into modality \emph{primitives}: phonemes for speech, characters for
handwriting and typing, and movement directions for cursor. Primitive onsets are
obtained by forced alignment for the discrete modalities
\citep{viterbi1967error, CTC, hira_forced_alignment}; cursor
trials are segmented at local minima in movement speed and each segment is labelled
by its mean-velocity direction. PCA is fitted jointly across modalities, with the
first three components capturing $68.7\%$ of the variance. Their projection shows
substantial overlap among the discrete modalities, while cursor forms a separate,
compact cluster (Figure~\ref{fig:latent}a). Within each modality, the latent
geometry aligns with attributes of how its primitives are produced
(Figure~\ref{fig:latent}b): speech phonemes organise by manner of articulation,
typed characters by the hand used to produce them, handwritten characters by
glyph shape, and cursor movements by direction. Although these production attributes are not provided as explicit supervision, they are reflected in CorticAll's learned latent organisation.

\begin{figure}[h]
\includegraphics[width=0.75\textwidth]{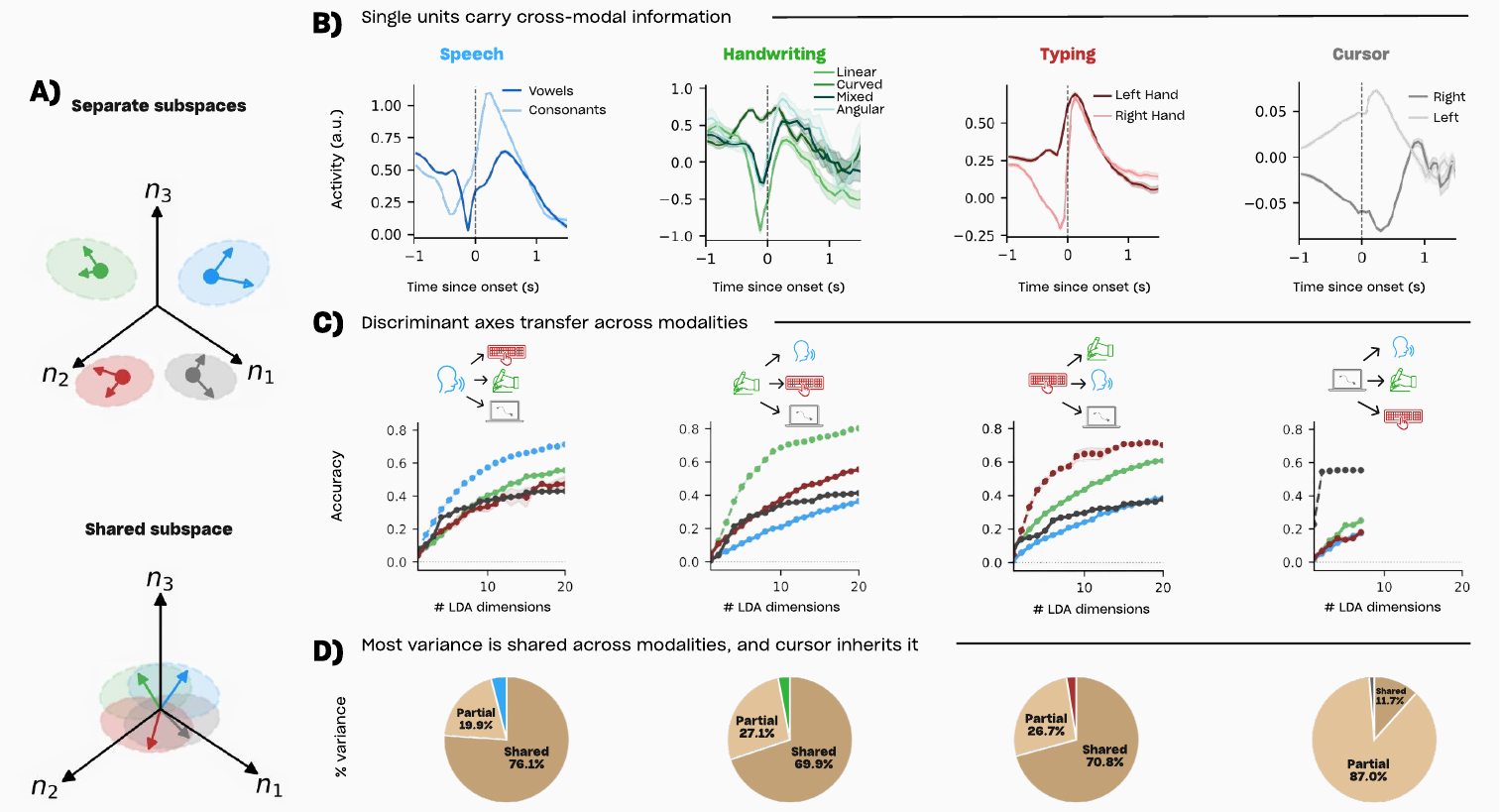}
\caption{\textbf{Speech, handwriting, and typing share a latent subspace that cursor
largely inherits.} (a) Two hypotheses: modality-private subspaces versus a single shared
subspace. (b) An example dimension from temporal transformer; trial-averaged activity (mean
$\pm$\,s.e.m.) aligned to primitive onset. (c) LDA axes fit on one modality; population activity from every other modality projected onto the same axes. In each plot, the chance-corrected accuracy is shown as a function of number of linear discriminants. (d) DySO variance decomposed in shared\,/\,partial\,/\,unique as pie charts.}
\label{fig:subspace}
\end{figure}

\paragraph{Latent subspaces are shared across modalities and participants.}
We ask whether CorticAll represents each modality in separate or shared subspaces
(Figure~\ref{fig:subspace}a). As a qualitative check, an example latent dimension (Figure~\ref{fig:subspace}b) is modulated across all four modalities, separating
speech vowels from consonants, curved from linear handwriting, left- from
right-hand typing, and leftward from rightward cursor movement. We quantify this by fitting linear discriminants (LDs) to distinguish primitive classes in one modality, then projecting the other modalities onto the same subspace (Figure~\ref{fig:subspace}c). Transfer is strong among speech, handwriting, and
typing, weaker to cursor, and weakest from cursor-derived axes. Finally, Dynamic
Subspace Overlap (DySO), generalising the two-condition analysis of
\citet{dekleva2024motor}, decomposes each modality's variance into dimensions
\emph{shared} across all modalities, \emph{partial} across a subset, or \emph{unique} to that modality (Figure~\ref{fig:subspace}d). Most variance in speech,
handwriting, and typing is fully shared ($76.1\%$, $69.9\%$, and $70.8\%$,
respectively), whereas cursor is mostly partial ($87.0\%$), with only $11.7\%$
fully shared and almost no unique variance. A complementary within-modality DySO
analysis across participants shows that the same behaviour is represented largely
in shared rather than participant-specific dimensions
(App.~\ref{sec:participant_dyso}, Figure~\ref{fig:participant_dyso}). Together,
these analyses suggest that CorticAll maps heterogeneous neural inputs into a
largely shared latent basis across participants and modalities, while cursor inherits a more restricted subset of that representation, possibly reflecting its lower-dimensional motor repertoire.

\section{Discussion}

Across machine-learning domains, scale has been a dependable route to better
performance. Our results, together with growing evidence from multi-participant
neural decoding \citep{crosssubject, crossspecies, ndt, Fogg2026, poyoplus},
suggest that intracortical BCIs can benefit from the same principle. Their central
obstacle is heterogeneity, which CorticAll addresses with a front-end that is shared across the corpus apart from a small identity embedding per electrode, allowing one end-to-end trained model to
pool data across participants, cortical regions, and four communication and control
modalities. This pooling is beneficial, not merely possible: fine-tuning the pooled
model gives lower error than the published state of the art on most datasets with baselines. Our results also show that not all additional data is equal. Data from the same modality helps reliably. Data from other modalities regularises small datasets, costs the largest slightly, and interacts asymmetrically, with the data-rich speech modality benefiting typing. Since modality gradients do not conflict, untuned loss balancing, data mixture, and model size are natural levers.

A participant absent from pretraining is the hardest case. CorticAll can ingest the new channel configuration without any architectural change, but it cannot decode it without labelled data: the new channel embeddings must be learned, and the spatial front-end must adapt along with them. With half an hour of data or less, neither fine-tuning nor training from scratch produced a usable decoder. With more data, starting from a model pretrained on other participants reduced the data needed for one participant, helped a second only once several hours were available, and was a disadvantage for a third. That the benefit fades with more target data agrees with NDT2 and NDT3 \citep{NDT2, ndt}; our curves add that its sign, not only its size, depends on the participant. Learning new identities alone was insufficient, in contrast to unit identification in motor decoding \citep{POYO, mojo} and in line with the adaptation of an input stage onto a frozen speech decoder \citep{Fogg2026}. One reading is that the present corpus covers some, but not all, of the neural patterns a new participant brings, so that transfer succeeds where they are covered; four participants cannot test this.

CorticAll also develops a largely shared latent
representation across participants and modalities. This is consistent with
evidence that neural population activity can reuse low-dimensional structure
across different motor behaviours \citep{gallego2018}, across related tasks
\citep{tafazoli2025}, and across individuals performing the same behaviour
\citep{spalding2026}. These are, however,
representations learned by CorticAll rather than direct measurements of a shared
biological subspace, so the observed overlap may reflect common neural
organisation, regularities of the behaviours, or structure induced by the labels
and training objective. Our results establish
supervised-on-scale as a viable way to exploit heterogeneous neural data, both for
joint decoding and as pretraining for subsequent fine-tuning, but they do not show that it is preferable to self-supervised or joint objectives, which may suit few-shot adaptation better.

Scaling further is constrained not by data collection alone: the number of implanted participants is growing \citep{patrickkrueger2025}, yet much of the data cannot be openly released. Naturalistic recordings are both valuable and sensitive: \citet{card2026longterm}
collected more than 3{,}800 hours of at-home BCI use that cannot be released because they capture private daily conversation. Learning from such data will require controlled access or local adaptation under participant control.

Several limitations remain. Adaptation to a new participant requires new Channel Identity embeddings and fine-tuning on labelled target data, which rules out zero-shot and few-shot use; inferring channel representations from minimal calibration data is a natural next step. Transfer is evaluated for speech only. The model is non-causal and evaluated offline (a first check of online use is in App.~\ref{app:streaming}), and cursor targets are decoded trajectories. We evaluate at the
phoneme and character level, short of deployable word-level communication. Comparisons with published results may still reflect differences in splits and protocols. Despite these limitations, pooling heterogeneous neural data across participants and modalities is feasible and beneficial.

\bibliographystyle{iclr2027_conference}
\bibliography{refs}

\appendix
\section{Appendix}

\subsection{Data details}
\label{sec:data_appendix}

The aggregated corpus comprises 11
publicly released source datasets, spanning 7 participants, 4 modalities, and
$\approx173$ hours of recording. Table~\ref{tab:datasets} summarises the
dataset-specific recordings and inputs used for modelling, while
Table~\ref{tab:participants} provides participant, implant, and clinical context.
Below we describe shared feature processing and the dataset-specific preprocessing
and train/validation splits.

\begin{table}[!htbp]
\caption{Aggregated intracortical datasets, grouped by source dataset. All
recordings use 64- or 96-channel Utah arrays. ``Count'' and ``power'' denote
spike count and spike-band power; Ch. gives channels used/total. In the implant
column, $\dagger$ marks implanted arrays excluded from modelling, and $\times n$
denotes the number of arrays in the corresponding area. Trials gives the number
of examples used for modelling. Bin denotes the temporal resolution of the
released features; all inputs are resampled to 20\,ms before modelling.}
\label{tab:datasets}
\tablebox{%
\begin{tabular}{@{}llll c rrlr ll@{}}
\toprule
\textbf{Dataset ref.} & \textbf{Modality} & \textbf{Subj.} & \textbf{Implant loc.} & \textbf{Ch. (u/t)} & \textbf{Trials} & \textbf{Hours} & \textbf{Span} & \textbf{Sess.} & \textbf{Feat.} & \textbf{Bin} \\
\cmidrule(lr){1-11}

\citet{Card2025Dataset} & Speech & T15 & i6v, s6v, 55b, M1 & 256/256 & 9{,}495 & 46.5 & 611d & 45 & count, power & 20\,ms \\
\cmidrule(lr){1-11}

\citet{Willet2023Dataset} & Speech & T12 & i6v, s6v, 44\,$\times$2$^\dagger$ & 128/256 & 9{,}680 & 16.9 & 119d & 24 & count, power & 20\,ms \\
\cmidrule(lr){1-11}

\citet{JudeSpeechDataset} & Speech & T17 & s6v\,$\times$2, 55b\,$\times$2$^\dagger$ & 128/256 & 4{,}124 & 10.3 & 140d & 13 & count, power & 20\,ms \\
\cmidrule(lr){1-11}

\citet{WairagkarSpeechDataset} & Speech & T15 & i6v, s6v, 55b, M1 & 256/256 & 1{,}675 & 12.1 & 128d & 13 & count, power & 10\,ms \\
\cmidrule(lr){1-11}

\multirow{4}{*}{\citet{KunzSpeechDataset}} & Speech & T12 & i6v, s6v & 128/128 & 500 & 0.8 & 1d & 1 & count, power & 20\,ms \\
& Speech & T15 & i6v, s6v, 55b, M1 & 256/256 & 665 & 3.0 & 308d & 3 & count, power & 10\,ms \\
& Speech & T16 & i6v, PEF/55b$^\dagger$, 6d\,$\times$2$^\dagger$ & 64/256 & 415 & 0.9 & 233d & 2 & count, power & 20\,ms \\
& Speech & T17 & s6v\,$\times$2, 55b\,$\times$2$^\dagger$ & 128/256 & 980 & 0.6 & 1d & 1 & count, power & 10\,ms \\
\cmidrule(lr){1-11}

\multirow{3}{*}{\citet{JudeTypingDataset}} & Typing & T17 & s6v\,$\times$2, 6d\,$\times$2, 55b\,$\times$2$^\dagger$ & 256/384 & 664 & 9.5 & 88d & 8 & count, power & 10\,ms \\
& Typing & T18 & 6d\,$\times$6 & 384/384 & 881 & 8.6 & 63d & 8 & count, power & 10\,ms \\
& Handwriting & T18 & 6d\,$\times$6 & 384/384 & 122 & 1.3 & 1d & 1 & count, power & 10\,ms \\
\cmidrule(lr){1-11}

\citet{WilletHandwritingDataset} & Handwriting & T5 & 6d\,$\times$2 & 192/192 & 730 & 9.4 & 252d & 10 & count & 20\,ms \\
\cmidrule(lr){1-11}

\citet{FanHandwritingDataset} & Handwriting & T5 & 6d\,$\times$2 & 192/192 & 938 & 11.7 & 286d & 21 & count & 20\,ms \\
\cmidrule(lr){1-11}

\citet{WilsonCursorDataset} & Cursor & T5 & 6d\,$\times$2 & 192/192 & 69{,}141 & 38.5 & 1764d & 103 & count & 20\,ms \\
\cmidrule(lr){1-11}

\citet{KarpowiczCursorDataset} & Cursor & T11 & 6d\,$\times$2 & 192/192 & 119 & 0.02 & n/a & 2 & count & 20\,ms \\
\cmidrule(lr){1-11}

\multirow{2}{*}{\citet{SingerClarkCursorDataset}} & Cursor & T15 & i6v, s6v, 55b, M1 & 256/256 & 2{,}176 & 2.2 & 429d & 3 & count, power & 10\,ms \\
& Speech & T15 & i6v, s6v, 55b, M1 & 256/256 & 554 & 1.0 & 429d & 3 & count, power & 10\,ms \\

\bottomrule
\end{tabular}%
}
\end{table}

\begin{table}[!htbp]
\caption{Participants contributing to the aggregated corpus. All arrays are
Blackrock Utah microelectrode arrays with 1.5\,mm electrodes; implants are
left-hemisphere unless otherwise indicated. Array counts give the full implant,
including arrays excluded from decoding (Table~\ref{tab:datasets}). Area targets
follow the HCP multimodal parcellation (6v: ventral premotor; 6d: dorsal premotor /
hand knob; 55b: middle precentral; 4/M1: primary motor; 44: inferior frontal;
PEF: premotor eye field). Clinical and anatomical details for T5--T17 are reported
by \citet{deo2026mosaic}; T18 details follow \citet{JudeTypingDataset}.}
\label{tab:participants}
\tablebox{%
\begin{tabular}{@{}lllll@{}}
\toprule
\textbf{Subj.} & \textbf{Aetiology} & \textbf{Arrays (implanted)} & \textbf{Array targets} & \textbf{Task-relevant status} \\
\midrule
T5  & Spinal cord injury (C4 AIS-C) & 2\,$\times$\,96\,ch & hand-knob 6d ($\times$2) & tetraplegia; full face/head movement \\
T11 & Spinal cord injury (C4 AIS-B) & 2\,$\times$\,96\,ch & hand-knob 6d ($\times$2) & tetraplegia; very limited arm movement \\
T12 & ALS (bulbar-onset)            & 4\,$\times$\,64\,ch & 6v ($\times$2); 44 ($\times$2, excluded) & anarthric; functionally independent (limb strength 3--4/5) \\
T15 & ALS                           & 4\,$\times$\,64\,ch & 6v ($\times$2), 55b, 4/M1 & anarthric (can vocalise); very limited body movement \\
T16 & Pontine stroke                & 4\,$\times$\,64\,ch & 6d ($\times$2), 6v, 55b (PEF border) & dysarthric; slow, quiet speech; limited upper-limb movement \\
T17 & ALS (rapidly progressive)     & 6\,$\times$\,64\,ch & 6d ($\times$2), 6v ($\times$2), 55b ($\times$2) & anarthric; quadriplegic; ventilator-dependent; eye movement only \\
T18 & Spinal cord injury (C4)       & 6\,$\times$\,64\,ch & 6d ($\times$4 left, $\times$2 right) & tetraplegia; no movement below C4 \\
\bottomrule
\end{tabular}%
}
\end{table}

\paragraph{Neural features and binning.}
Each array channel contributes threshold-crossing spike counts (``count'') and,
where available, spike-band power (``power''). The T5 and T11 handwriting and
cursor datasets provide spike counts only; all remaining datasets provide both
features. Regardless of the preprocessing supplied with each release, we
re-normalise all features by z-scoring within each recording block or session and
clip the resulting values at $\pm10$. All datasets are resampled to a common
20\,ms temporal resolution before modelling. Count and power features are
concatenated count-first into a per-participant vector, with channels ordered
according to each release's native channel map; the Willett speech dataset
additionally applies the fixed spatial permutation supplied with the release.
Arrays retained for decoding and the resulting channel counts are listed in
Table~\ref{tab:datasets}.

\paragraph{Speech datasets.}
\textbf{Willett~2023 (T12).}
We use the attempted-speech dataset released for the Brain-to-Text 2024
competition, retaining only the two ventral area-6v arrays as in the original
work. The official train/validation split is used (8{,}800/880 trials), while the
1{,}200-trial blinded competition hold-out is omitted. \textbf{Card~2025 (T15).}
We use the attempted-speech dataset released for the Brain-to-Text 2025
competition and retain the full four-array T15 implant. We follow the official
train/validation split (8{,}069/1{,}426 trials); the 1{,}450-trial official test
set is omitted. \textbf{Jude speech (T17).}
We retain the two ventral-6v arrays used in the original intended-speech study.
The release does not provide a standard train/validation partition, so we construct
one following the evaluation setup in the official code: 54 trials from recording
day 68 form the validation set and the remaining 4{,}070 trials are used for
training. The original study also reports PER on day 68, allowing direct comparison
on the same evaluation data. \textbf{Wairagkar~2024 (T15).}
We use the full four-array T15 layout. To avoid overlap with the Card dataset, we restrict training to 1{,}585 trials from recording days not represented in Card. Validation set comprises 90 trials denoted as "benchmark set" in original study, which was also used to provide the baseline performance.
 \textbf{Kunz~2025 (T12, T15, T16, T17).}
This multi-participant attempted/imagined-speech dataset contains word-only and
full-sentence recordings and does not provide a single evaluation protocol across
participants. For T12, T15, and T16, we follow the evaluation convention of
\citet{crossspecies}, utilizing only the full-sentence trials, using the 50-word-vocabulary trials for validation and the
remaining trials for training. This yields train/validation counts of 400/100,
615/50, and 365/50, respectively. T17 contains only single-word trials, so we
instead construct an 80/20 split stratified by word (784/196). \textbf{Singer-Clark speech (T15).}
The speech-production blocks recorded during simultaneous speech and cursor
control are routed to the speech head. They use the same split as the corresponding
cursor dataset described below (554 trials total).

\paragraph{Handwriting datasets.}
\textbf{Willett~2021 (T5).}
We use attempted handwriting recorded from the two hand-knob 6d arrays, with
spike counts as the only neural feature and the official train/validation split
(502/228 trials). The 31-symbol target set contains the 26 lowercase letters,
comma, apostrophe, question mark, period, and space; T5 produced period and space
as `\textasciitilde' and `>'. Characters were written in print, each on top of
the previous one. We did not identify subsequent work reporting directly comparable CER on the same released split. \textbf{Fan~2023 (T5).} This later T5 handwriting collection uses the same two 6d arrays and spike-count-only. We use the release's official session-hold-out split, which matches the evaluation split used in the original study, giving train 739 / val 199 splits. The dataset is also included in the
FALCON benchmark, but FALCON defines its own train/test partition and its reported
scores are therefore not directly comparable to ours. We did not identify other
published results using the split evaluated in this study, other than the original work. \textbf{Jude handwriting (T18).}
We use attempted handwriting recorded from all six 6d arrays, with the same
protocol and targets as the Willett handwriting dataset. We reserve 20\% of trials
for validation, prioritising globally unique sentences so that no sentence occurs
in both splits (98/24 trials).

\paragraph{Typing datasets.}
\textbf{Jude typing (T17, T18).}
We use bimanual attempted typing with gesture-encoded character targets. For T17,
we retain the two s6v and two 6d arrays; for T18, we use all six 6d arrays. We follow the
block-level train/validation assignments provided with the released data and
evaluate on these validation blocks. The original study reports CER separately for
each validation day rather than as a single aggregate value; for the benchmark in
Table~\ref{tab:results}, we therefore construct one overall CER by averaging the
reported day-level values weighted by the number of validation trials on each day.

\paragraph{Cursor datasets.}
\textbf{Wilson~2025 (T5).}
We split the cursor-control data 80/20 under a fixed seed, stratified by task
(55{,}312/13{,}829 trials), and compute velocity normalisation on training data
only before applying it to validation. With 103 sessions spanning
$\approx4.8$ years, this is the largest and longest-running dataset in the corpus. In multi-dataset training runs we cap it at 20{,}000 training trials so that it does not dominate the cursor updates. \textbf{Karpowicz~2025 (T11).}
For the memory-guided reaching task, successful non-calibration trials are
segmented into short ($\leq600$\,ms) outward reaches using a strict recentre-jump
detector. This yields 119 reaches from 1{,}116 original trials, which are split
80/20 under a fixed seed and stratified by day and target (95/24). \textbf{Singer-Clark cursor (T15).}
For centre-out and grid cursor control, centre-out trials are divided into outward
and return sub-reaches. We then apply an 80/20 fixed-seed split stratified by
calibration flag and recording day (1{,}740/436 trials).

\subsection{Architecture ablations and frontend comparison}
\label{sec:ablations}

\begin{figure}[!htbp]
    \centering
    \includegraphics[width=\textwidth]{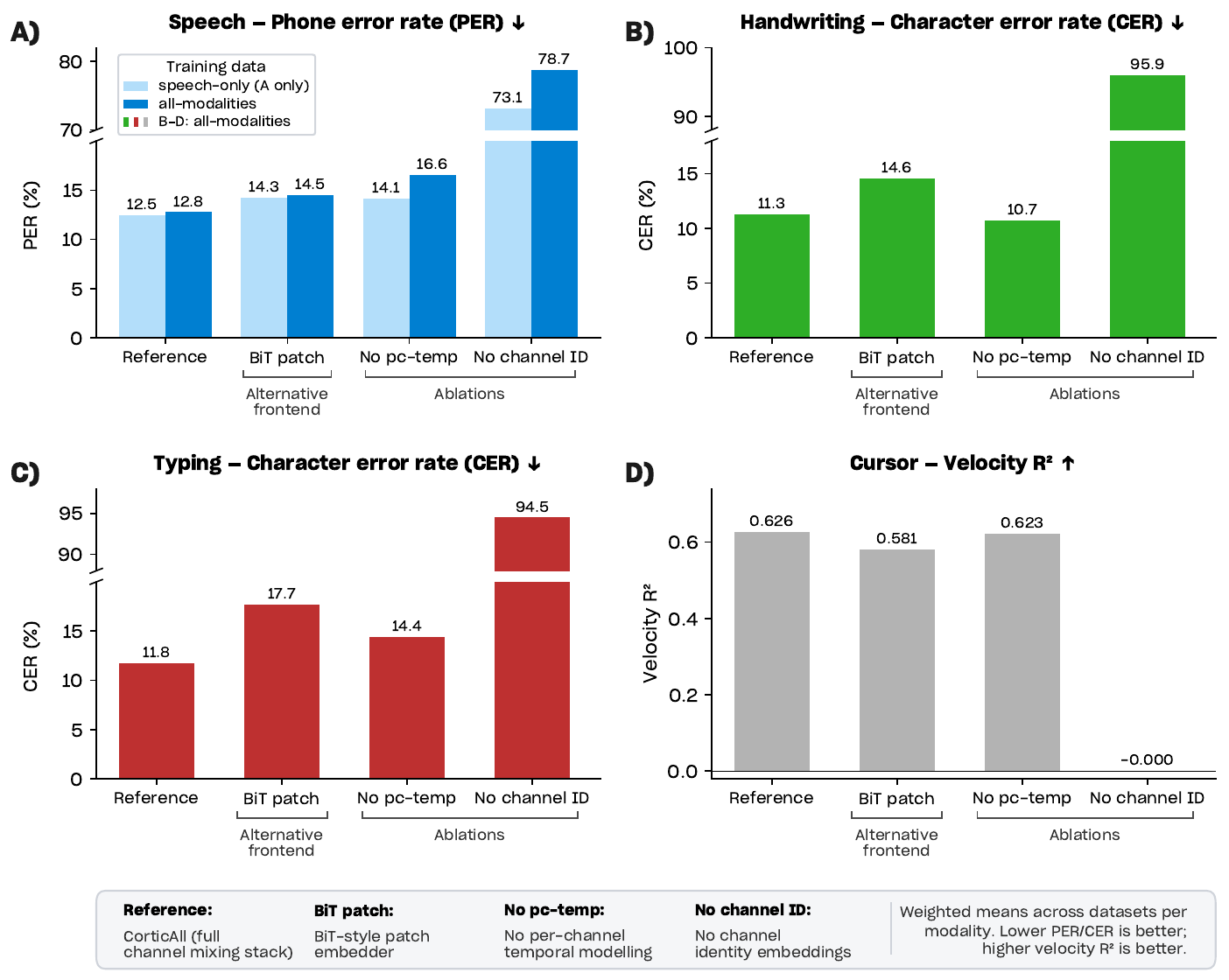}
    \caption{\textbf{CorticAll architecture ablations and frontend comparison.}
    We compare the reference architecture with a BiT-style dataset-specific linear patch embedder and two ablations: removal of per-channel temporal modelling (\textbf{No pc-temp}) and removal of channel identity embeddings (\textbf{No channel ID}). Bars report weighted mean performance across datasets within each modality from a single training seed, evaluated at the best per-modality validation checkpoint; speech additionally includes a speech-only training condition. Lower PER and CER indicate better performance, whereas higher velocity $R^2$ is better.}
    \label{fig:architecture_ablation}
\end{figure}

CorticAll is designed to operate on heterogeneous intracortical recordings while sharing as much of the model as possible across datasets, participants, and modalities. Its channel-mixing stack generalizes the dataset-specific feature extractors used in prior work into a shared module reused across datasets. Persistent channel identity is central to this formulation, while processing channels separately before mixing also enables temporal modelling within each channel, in addition to the temporal modelling applied after channels are combined. We therefore ablate both channel identity and this per-channel temporal modelling stage, and compare the shared frontend with the dataset-specific linear patch embedder used by the BiT family of models \citep{crossspecies,bit}. Figure~\ref{fig:architecture_ablation} reports weighted mean performance across datasets within each modality from single-seed models trained from-scratch, jointly across all modalities; for speech, we additionally report speech-only training.

Removing \textbf{channel identity embeddings} causes decoding performance to collapse across all four modalities. Although CorticAll supports variable channel configurations, the channels therefore cannot be treated as exchangeable: the model requires persistent information about which channel generated each neural feature. For the discrete decoding tasks, the residual non-zero performance reflects degenerate predictions dominated by blanks and a small number of high-frequency tokens (speech: SIL/AH/DH; typing: I; handwriting: E/T), rather than meaningful decoding. The same behaviour is observed for speech under both speech-only and all-modality training.

Removing \textbf{per-channel temporal modelling} has a more modality-dependent effect. It substantially degrades speech decoding, particularly under all-modality training, and also worsens typing performance, while the changes for handwriting and cursor decoding are comparatively small in this single-seed comparison. This suggests that modelling temporal structure within individual channels provides an important additional degree of freedom for some communication behaviours, beyond temporal modelling performed only after channels have been combined.

Finally, replacing the shared channel-mixing stack with the \textbf{BiT-style linear patch embedder} consistently degrades performance across all four modalities, for speech under both speech-only and all-modality training. This choice of the front-end also governs how the models scale: each BiT projection costs about $3{,}000$ parameters per electrode, totalling $10.5$M ($46\%$ of the $23.0$M all-modality model) and growing with every dataset added, while CorticAll encodes dataset identity through additive channel embeddings at $128$ parameters per electrode ($\sim$24$\times$ fewer), keeping its dataset-specific footprint essentially flat ($0.33$M, $\sim$2\% of its $14.3$M). At the current $16$ dataset-participant frontend instantiations the two are already $23.0$M versus $14.3$M, and the gap widens with every participant added. Sharing the frontend thus improves accuracy and parameter efficiency at once.

\subsection{Cross-participant subspace sharing}
\label{sec:participant_dyso}

\begin{figure}[!htbp]
\includegraphics[width=0.7\textwidth]{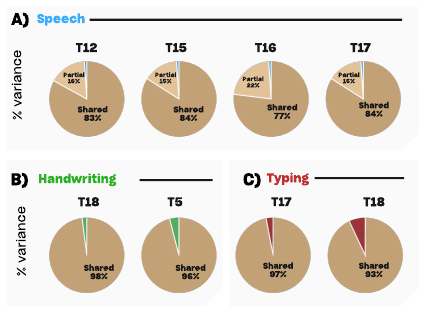}
\caption{\textbf{Latent subspaces are largely shared across participants within
each modality.} DySO is applied across participants separately for speech,
handwriting, and typing. Pie charts show the fraction of each participant's latent
variance lying in dimensions shared across all participants, shared with only a
subset (\emph{partial}), or unique to that participant.}
\label{fig:participant_dyso}
\end{figure}

We further apply DySO across participants within each modality to ask whether the
shared model forms participant-specific or common latent subspaces. Speech, which
contains four participants, shows predominantly shared variance across all
participants ($77$--$84\%$), with most of the remainder lying in dimensions shared
by only a subset of participants. Handwriting and typing, each represented by two
participants, show even stronger overlap, with $96$--$98\%$ and $93$--$97\%$ of
variance shared, respectively (Figure~\ref{fig:participant_dyso}). Thus, within a
fixed behaviour, CorticAll's latent representation is largely shared across
participants rather than partitioned into participant-specific subspaces.

\subsection{Qualitative decoding examples}
\label{app:examples}

\begin{figure}[!htbp]
\includegraphics[width=0.99\textwidth]{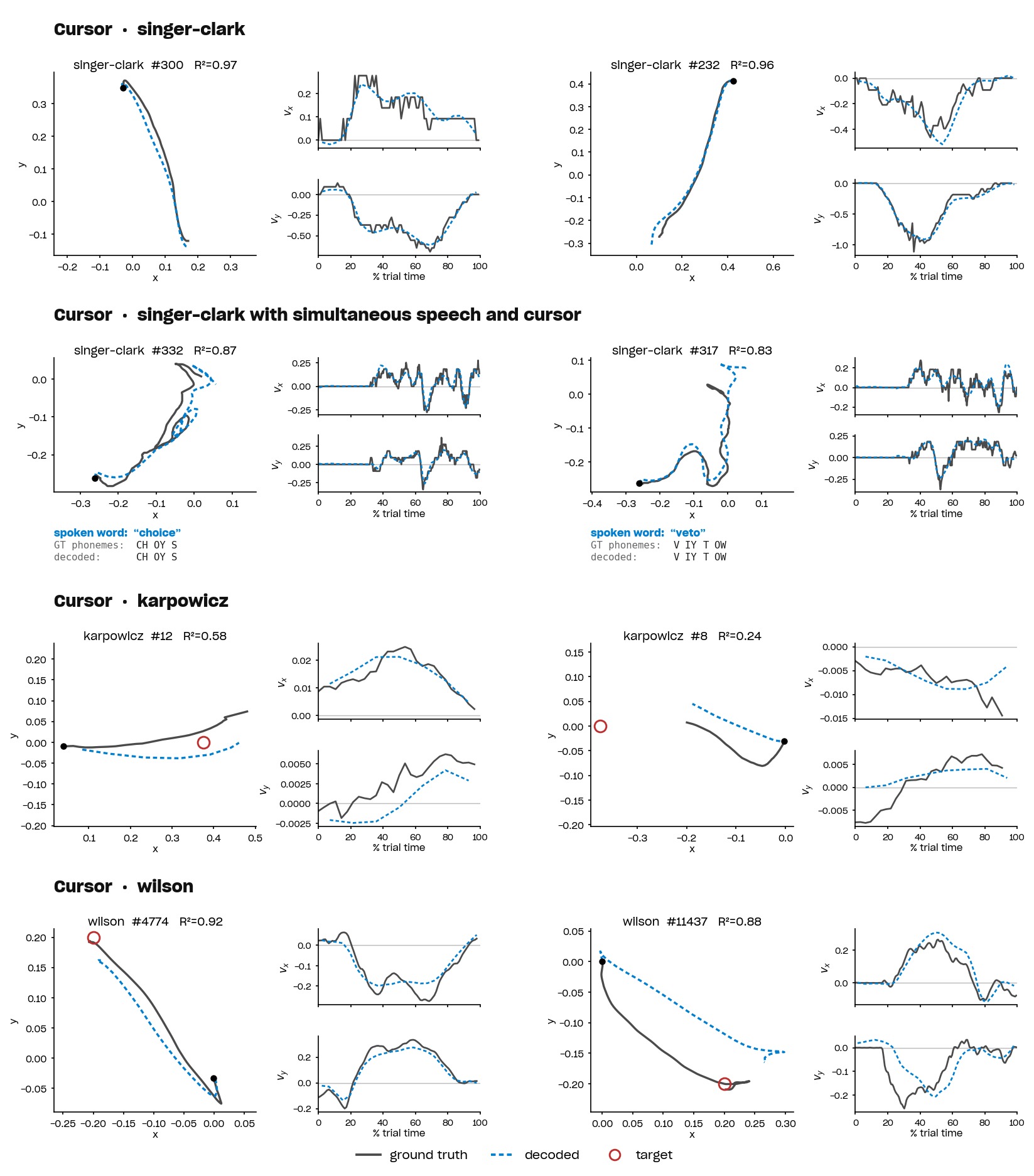}
\caption{\textbf{Qualitative cursor-decoding examples.} Each trial shows the 2-D
trajectory (left; position integrated from decoded velocity) and the decoded
$v_x, v_y$ traces over normalised trial time (right), annotated with velocity
$R^2$. Ground truth is solid grey, decoded output dashed blue, target an open red
circle. The second row shows singer-clark trials where the same model decodes
cursor and speech simultaneously (phonemes shown beneath).}
\label{fig:examples-cursor}
\end{figure}

\begin{figure}[!htbp]
\includegraphics[width=0.99\textwidth]{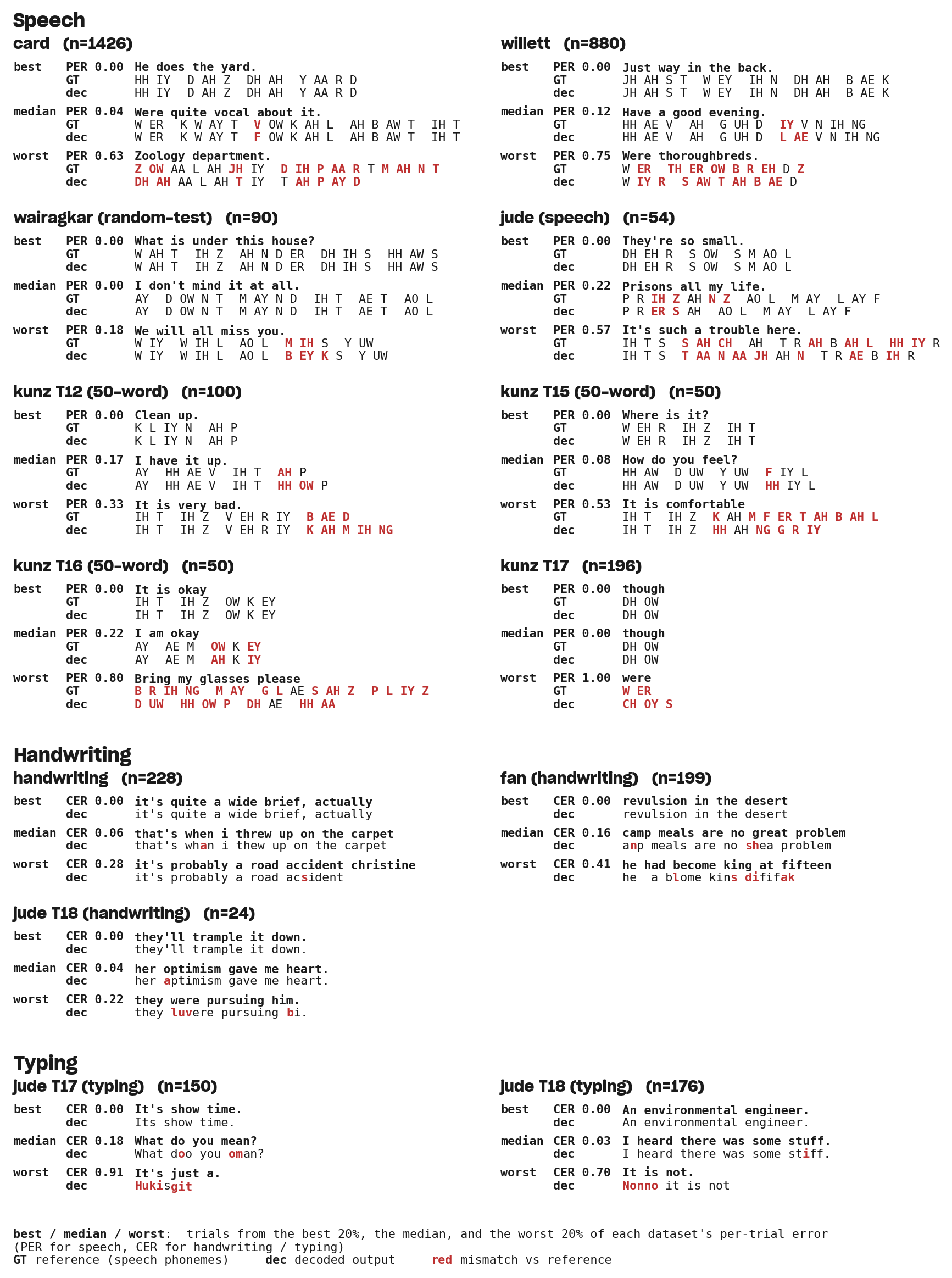}
\caption{\textbf{Qualitative decoding examples for the discrete modalities.} Best-$20\%$, median, and
worst-$20\%$ trials per dataset by per-trial error (PER speech, CER
handwriting/typing; $n$ = val trials). \texttt{GT} reference, \texttt{dec} greedy
output (no LM), \textcolor{red}{red} = mismatch.}
\label{fig:examples-discrete}
\end{figure}

\subsection{Architecture details}
\label{app:arch}

Table~\ref{tab:arch} lists the full hyperparameters of CorticAll and
Table~\ref{tab:model-params} its parameter budget; here we record only the
details not already given by the figure, the main text, or those tables.

\paragraph{Training-time details.}
Datasets that provide only one of the two per-channel features have the missing
feature replaced by a learned mask token, so a single front-end consumes both
single- and dual-feature recordings unchanged. During training the tokeniser
inputs are augmented with additive Gaussian noise and a random baseline shift
(one constant per feature, added across all channels and timesteps of the trial).
The per-channel temporal block is applied as a gated residual with LayerScale,
initialised near-identity so it is engaged gradually over training.

\begin{table}[!htbp]
\caption{Architecture hyperparameters of CorticAll.}
\label{tab:arch}
\tablebox{%
\begin{tabular}{@{}p{0.40\textwidth} p{0.54\textwidth}@{}}
\toprule
\textbf{Component / hyperparameter} & \textbf{Value} \\
\midrule
\multicolumn{2}{@{}l}{\emph{Input \& Channel Tokeniser}} \\
Input features per channel        & spike count, spike-band power (2); $+$ binary presence flag ($\Rightarrow$ 4 conv channels) \\
Gaussian smoothing $\sigma$       & 2.0 bins, 20-tap kernel (fixed) \\
Conv stack                        & 2 $\times$ Conv1d (stride 2, kernel 5, 64 hidden channels) $+$ GELU; GroupNorm(1) then output LayerNorm \\
Total temporal stride             & 4 \quad(one token / 4 bins, 80\,ms) \\
Per-channel width $d_{\text{chan}}$ & 128 \\
\midrule
\multicolumn{2}{l}{\emph{Channel Identity \& per-channel temporal contextualiser}} \\
Channel Identity embedding        &  per (dataset, channel); dim 128 ($=d_{\text{chan}}$) \\
Temporal contextualiser           & depthwise temporal conv (ConvNeXt-style): pointwise $\times2$ $+$ depthwise $k{=}127$ $+$ FFN ($\times4$), gated residual $+$ LayerScale \\
Dropout                           & 0.1 \\
\midrule
\multicolumn{2}{l}{\emph{Channel Mixer (global--local cross-attention)}} \\
Channel encoder                   & 3 layers, 4 heads \\
Learned queries                   & 8 \\
Readout attention                 & 4 heads, dim/head 32 \\
Mixer dropout                     & 0.2 \\
Fused token width $d_{\text{model}}$ & 384 \\
\midrule
\multicolumn{2}{l}{\emph{Temporal Transformer}} \\
Layers / heads / dim-per-head     & 7 / 6 / 64 \\
MLP ratio                         & 4 \\
Dropout                           & 0.3 \\
Positional encoding               & relative, learnable (per-layer bias) \\
Input dropout                     & 0.2 \\
\midrule
\multicolumn{2}{l}{\emph{Decoding heads (linear)}} \\
Speech / handwriting / typing heads & 41 / 32 / 31 classes (incl.\ CTC blank) \\
Cursor                            & 2 (2-D velocity) \\
\bottomrule
\end{tabular}%
}
\end{table}


\paragraph{Parameter budget.}
Table~\ref{tab:model-params} breaks down the $14{,}315{,}837$ parameters of the
model. The Temporal Transformer dominates (${\approx}87\%$), while the entire
spatial front-end (tokeniser, identity embeddings, per-channel temporal block and
channel mixer) accounts for only ${\approx}13\%$ and the task heads for the
remainder. The backbone is fixed regardless of how many datasets are used: the
\emph{only} component that grows with the data is the channel-identity embedding,
which adds exactly $128$ parameters per electrode (from $8{,}192$ for a 64-channel
array to $49{,}152$ for a 384-channel array, ${\approx}0.33$M across the $12$
current arrays). Adding a new dataset therefore introduces just its own
identity block and shares everything else.

\begin{table}[!htbp]
\caption{CorticAll parameter budget: 14{,}315{,}837 parameters in total, with
    percentages taken of the total.}
\label{tab:model-params}
\tablebox{%
\small
  \setlength{\tabcolsep}{6pt}
  \renewcommand{\arraystretch}{1.15}
\begin{tabular}{@{}l r r@{}}
    \toprule
    Component & Params & \% \\
    \midrule
    Temporal transformer \textnormal{\footnotesize(7 layers, $d{=}384$, 6 heads, MLP$\times$4)} & 12.42\,M & 86.7 \\
    Channel mixer / neural tokenizer & 1.81\,M & 12.7 \\
    \quad Global--local aggregator & 1.24\,M & 8.7 \\
    \quad Channel-identity embeddings (all datasets) & 0.33\,M & 2.3 \\
    \quad PC-temporal conv $+$ FFN & 0.23\,M & 1.6 \\
    \quad Input projection / norm / mask tokens & 0.02\,M & 0.1 \\
    Conv encoder (feature extractor) & 0.04\,M & 0.3 \\
    Task heads (CTC speech/hw/typing $+$ motor) & 0.04\,M & 0.3 \\
    \midrule
    \textbf{Total} & \textbf{14.32\,M} & \textbf{100} \\
    \bottomrule
  \end{tabular}%
}
\end{table}

\subsection{Training and optimisation details}
\label{sec:hyperparameters}

This appendix expands on Section~\ref{sec:training}. Shared optimisation, loss,
and augmentation settings are in Table~\ref{tab:train}; the per-regime pool,
initialisation, and the few settings that differ across regimes are in
Table~\ref{tab:regimes}. The five regimes themselves are defined in
Section~\ref{sec:training}; the LOPO fine-tuning recipe is described in Section~\ref{app:transfer}.

\paragraph{Optimisation, loss balancing, and compute.}
All models are optimised with AdamW under linear warmup and cosine decay
(Table~\ref{tab:train}). When several modalities are trained jointly, per-batch
gradient magnitudes swing by more than an order of magnitude depending on the
modality mix, which destabilises training in two ways that we address together.
First, each head's loss is divided by an exponential moving average of its own
recent magnitude (decay $0.99$, roughly a 100-step horizon) before its fixed
weight is applied, so no single modality dominates the total purely through loss
scale. Second, we shorten AdamW's second-moment horizon by lowering $\beta_2$ from
$0.999$ to $0.95$ for high-variance cursor runs, so a
single gradient spike no longer inflates the update for the following
${\sim}1000$ steps. All runs use bf16 mixed precision and train on a single
NVIDIA~H100, with no multi-GPU parallelism. Across the three seeds, the training runs behind Table~\ref{tab:results} total ${\approx}3{,}250$ H100-hours. The
leave-one-participant-out regime is the most expensive per experiment, since every held-out participant requires its own pretraining run of several tens of H100-hours; we therefore train one base model per held-out participant, with a single seed.

\paragraph{Augmentation.}
Beyond the additive noise and per-trial offset listed in Table~\ref{tab:train},
we apply time masking of \citet{bit} during training: up to ten contiguous spans are masked until
$15\%$ of a trial's valid frames are covered, and the masked positions (at the
input to the Temporal Transformer) are replaced by a learned mask token, so the
model must infer them from temporal context.

\paragraph{Cursor velocity normalisation.}
Because the cursor datasets are recorded in different native units and span very
different velocity scales, we z-score each cursor dataset's 2-D velocity targets
before computing the Huber loss, so that the regression objective is comparable
across datasets and no single dataset dominates the motor head.

\paragraph{Reuse of channel-identity embeddings.}
When several datasets originate from the same participant, we can optionally tie
their channel-identity embeddings, signalling to the model that these recordings
share a physical substrate even though they are separate datasets. We found this
tying to be beneficial only when a set of conditions hold jointly, and detrimental
otherwise: (i) the datasets are collected relatively close in time, since chronic
intracortical recordings drift over days and weeks
\citep{perge2013, jarosiewicz2015}, so a shared identity becomes inconsistent as
the signal-to-behaviour relationship shifts; (ii) they engage the same cortical
territory, since speech tends to recruit ventral premotor cortex (area 6v) whereas
handwriting and typing typically recruit the dorsal hand-knob (area 6d), so tying identities
across these modalities would force the channel mixer to find a compromise between the importance of a given channel/region when determining the collapsing formula; and (iii) the electrode-to-electrode correspondence across datasets is
known, i.e.\ channel $i$ refers to the same electrode in both. Under these
criteria we tie embeddings for T15 in speech (\emph{card} and \emph{wairagkar};
Kunz~T15 is excluded due to separation in time), T17 in speech (\emph{jude} and \emph{kunz\_t17}), T5 in handwriting
(\emph{willet} and \emph{fan}), and T18 across typing and handwriting (both collected in
the same period and from the same cortical region). We stress that these are
observations gathered during model development rather than rigorously ablated
findings. In LOPO pretraining and fine-tuning the held-out participant's datasets
receive newly initialised embeddings.

\paragraph{Checkpoint selection.}
All reported results use the final checkpoint of a run (Section~\ref{app:eval}). The only use of validation data for selection is the choice of the pretraining checkpoint from which fine-tuning starts: in-pool and LOPO fine-tuning runs are initialised from a checkpoint of the pooled run with the best validation metric over the pool (in most cases the best modality-level weighted mean, in a few the best value for the target dataset or for another modality head).

\paragraph{Hyperparameter optimisation.}
We performed no systematic hyperparameter search: there were no sweeps, and only
minimal manual tuning during development. The settings in
Tables~\ref{tab:train}~and~\ref{tab:regimes} are therefore lightly-tuned defaults
rather than an optimised configuration, and we expect headroom from more careful
tuning.

\begin{table}[!htbp]
\caption{Training, optimisation, and augmentation hyperparameters shared across
regimes. Per-regime settings (epochs, $\beta_2$, gradient clip, loss
normalisation, $\lambda_{\text{speech}}$) are given in Table~\ref{tab:regimes}.}
\label{tab:train}
\tablebox{%
\begin{tabular}{ll}
\toprule
\textbf{Hyperparameter} & \textbf{Value} \\
\midrule
\multicolumn{2}{l}{\emph{Optimisation}} \\
Optimiser                         & AdamW \\
$\beta_1$                         & 0.9 \\
Weight decay                      & $10^{-4}$ \\
Base learning rate                & $3\times10^{-4}$ \\
Warmup                            & 500 steps, linear \\
LR schedule                       & cosine decay to $1\%$ floor \\
Precision                         & bf16 mixed \\
Parallelism                       & single H100 per run \\
Evaluated seeds                       & 42, 2, 3 \\
\midrule
\multicolumn{2}{l}{\emph{Loss}} \\
Speech / handwriting / typing     & CTC (blank $=0$, zero-infinity) \\
Cursor                            & Huber ($\delta=1.0$), masked to valid bins \\
Loss normalisation                & EMA, decay 0.99 (full-multimodal only) \\
$\lambda_{\text{hw/typing/cursor}}$ & 1.0 \\
\midrule
\multicolumn{2}{l}{\emph{Augmentation (training only)}} \\
Additive noise std                & 0.2 \\
Per-trial offset std              & 0.05 \\
Time masking                      & 15\% of frames \\
\bottomrule
\end{tabular}%
}
\end{table}

\begin{table}[!htbp]
\caption{Per-regime training configuration. Dashes denote settings that do not
apply (loss normalisation is only needed when modalities are mixed).
$^{\dagger}$Cursor from-scratch uses $\beta_2{=}0.99$. $^{\ddagger}$Cursor
within-modality uses $\beta_2{=}0.95$ and gradient clip 0.5.}
\label{tab:regimes}
\tablebox{%
\begin{tabular}{lllrrrcr}
\toprule
\textbf{Regime} & \textbf{Training pool} & \textbf{Init} & \textbf{Epochs} & \textbf{$\beta_2$} & \textbf{Gradient clip} & \textbf{Loss norm} & \textbf{$\lambda_{\text{speech}}$} \\
\midrule
1. Single-dataset            & one dataset                              & scratch            & 800        & 0.999$^{\dagger}$  & 0.7 & --         & 1.0 \\
2. Within-modality           & all datasets, one modality               & scratch            & 800        & 0.999$^{\ddagger}$ & 0.7$^{\ddagger}$ & -- & 1.0 \\
3. Full multimodal           & all datasets, all modalities             & scratch            & 800        & 0.999 & 0.5 & \cmark{} & 2.0 \\
4. In-pool fine-tuning       & one target (present in pool)             & ckpt (2 or 3)      & 400--800   & 0.999 & 0.7 & --         & 1.0 \\
5. LOPO fine-tuning          & speech $\setminus$ participant, then one target & scratch $\to$ ckpt & 800 $\to$ 50\,+\,750 & 0.999 & 0.7 & --      & 1.0 \\
\bottomrule
\end{tabular}%
}
\end{table}


\subsection{Evaluation protocol, confidence intervals, and checkpoint selection}
\label{app:eval}

\paragraph{Protocol.}
Every number in Tables~\ref{tab:results} and~\ref{tab:lopo} is computed from the final checkpoint of a run, in full precision, one trial at a time, on the validation split of Section~\ref{sec:data_appendix}. We do not use a separate test set: for most datasets the validation split is the only labelled held-out data, and the test labels of the Brain-to-Text benchmarks are not public and are scored by word error rate after language-model rescoring. All results are therefore validation results. We did not run a hyperparameter sweep (Section~\ref{sec:hyperparameters}). During development we performed limited manual tuning, mainly of the Channel Mixer, using the validation metric aggregated over all datasets, while the Temporal Transformer's stack and hyperparameters were retained from \citet{bit}. Reporting final rather than best checkpoints ensures that no checkpoint is selected on the reported data. Table~\ref{tab:results_best} reproduces the best-checkpoint results of the original submission for comparison. The modality means differ from the final-checkpoint values by at most $0.9$ points for the discrete modalities, with larger differences on the small Kunz datasets, and by up to $0.06$ $R^2$ for cursor, where most of the difference comes from the batched evaluation used in the original submission.

\paragraph{Held-out test check.}
Because all results above are on validation splits, we ran one check on data that no development choice has touched. The Brain-to-Text benchmarks score word error rate (WER) on test sets whose labels are not public. We adapted a pretrained Whisper decoder \citep{radford2023whisper} with LoRA to read the frozen all-modality CorticAll encoder (encoder weights not updated; one seed; encoder checkpoint selected on validation speech PER; greedy decoding without language-model rescoring; not optimised) and submitted its output. Test WER was $7.8\%$ on Brain-to-Text 2025 (Card, T15) and $10.8\%$ on Brain-to-Text 2024 (Willett, T12), against $7.7\%$ and $15.6\%$ on the corresponding validation splits. Test error is thus in line with or below validation error, which is consistent with the encoder's performance not having been inflated by development on the validation splits. Word-level decoding is otherwise outside the scope of this paper.

\paragraph{Bootstrap.}
For each cell we average per-trial edit counts over seeds and draw 10{,}000 bootstrap resamples of clusters of validation trials that share a target sentence (trials for cursor, and for Kunz~T17, which has only seven distinct words). Weighted means use stratified resampling. Differences between regimes are paired on identical trials. Seeds are not resampled, so the intervals reflect the finite validation sets, which is the concern for the smallest splits (24 to 100 trials). Table~\ref{tab:ci} gives the 95\% intervals for every cell of Table~\ref{tab:results} and Table~\ref{tab:paired} the paired differences between regimes.

\begin{table}[!htbp]
\caption{95\% bootstrap confidence intervals for Table~\ref{tab:results} (final checkpoint; point estimate [interval]).}
\label{tab:ci}
\tablebox{%
\begin{tabular}{ll ccc cc}
\toprule
 & & \multicolumn{3}{c}{\textbf{From scratch}} & \multicolumn{2}{c}{\textbf{In-pool fine-tuned from}} \\
\cmidrule(lr){3-5}\cmidrule(lr){6-7}
\textbf{Dataset} & \textbf{Subj.} & Single & Within-mod. & All-mod. & Within-mod. & All-mod. \\
\midrule
\multicolumn{7}{@{}l}{\textit{Speech, PER (\%)}} \\
Card & T15 & 8.6 [8.1, 9.1] & 8.0 [7.5, 8.4] & 9.0 [8.5, 9.5] & 7.0 [6.6, 7.5] & 7.6 [7.1, 8.1] \\
Willett & T12 & 14.6 [13.8, 15.4] & 14.8 [14.0, 15.6] & 16.7 [15.9, 17.6] & 13.7 [12.9, 14.5] & 14.9 [14.1, 15.7] \\
Kunz & T12 & 26.9 [23.1, 31.0] & 16.8 [13.8, 19.9] & 15.9 [13.2, 18.7] & 17.6 [14.1, 21.3] & 13.9 [11.2, 16.9] \\
Kunz & T15 & 27.0 [22.9, 31.4] & 17.4 [13.2, 21.9] & 16.5 [12.3, 20.9] & 13.6 [9.9, 17.8] & 15.6 [11.5, 19.8] \\
Kunz & T16 & 24.2 [18.7, 30.1] & 33.0 [26.7, 39.5] & 24.3 [18.8, 30.4] & 25.9 [19.7, 32.4] & 21.8 [16.2, 27.9] \\
Kunz & T17 & 35.9 [31.2, 40.5] & 32.1 [27.4, 36.8] & 34.9 [30.4, 39.3] & 30.4 [25.5, 35.2] & 31.9 [27.3, 36.6] \\
Jude & T17 & 35.0 [31.7, 38.3] & 25.0 [21.8, 28.1] & 27.1 [24.1, 30.1] & 25.5 [22.1, 28.9] & 25.6 [22.7, 28.5] \\
Wairagkar & T15 & 12.7 [11.0, 14.5] & 3.8 [2.9, 4.8] & 4.7 [3.6, 5.9] & 4.1 [3.0, 5.2] & 4.2 [3.1, 5.4] \\
\multicolumn{2}{@{}l}{\textit{Weighted mean}} & 14.2 [13.7, 14.7] & 12.8 [12.3, 13.3] & 14.0 [13.5, 14.5] & 11.8 [11.3, 12.3] & 12.4 [11.9, 12.9] \\
\midrule
\multicolumn{7}{@{}l}{\textit{Handwriting, CER (\%)}} \\
Willett & T5 & 8.3 [7.2, 9.8] & 7.1 [6.1, 8.6] & 8.0 [6.9, 9.5] & 7.2 [6.2, 8.7] & 7.2 [6.1, 8.7] \\
Fan & T5 & 18.0 [16.7, 19.3] & 16.1 [14.9, 17.4] & 18.3 [17.2, 19.5] & 15.8 [14.5, 17.1] & 14.9 [13.8, 16.0] \\
Jude & T18 & 9.1 [7.3, 11.1] & 2.3 [1.4, 3.5] & 3.6 [2.5, 5.1] & 2.3 [1.2, 3.6] & 2.3 [1.6, 3.3] \\
\multicolumn{2}{@{}l}{\textit{Weighted mean}} & 12.6 [11.8, 13.5] & 10.8 [10.0, 11.8] & 12.3 [11.5, 13.2] & 10.7 [9.9, 11.7] & 10.3 [9.6, 11.2] \\
\midrule
\multicolumn{7}{@{}l}{\textit{Typing, CER (\%)}} \\
Jude & T17 & 30.5 [28.6, 32.3] & 26.2 [24.4, 28.0] & 24.9 [23.1, 26.8] & 25.3 [23.5, 27.2] & 23.0 [21.1, 25.0] \\
Jude & T18 & 6.5 [5.5, 7.6] & 6.3 [5.4, 7.3] & 5.4 [4.5, 6.4] & 6.0 [5.1, 7.0] & 4.7 [3.8, 5.5] \\
\multicolumn{2}{@{}l}{\textit{Weighted mean}} & 17.5 [16.5, 18.6] & 15.5 [14.5, 16.4] & 14.4 [13.4, 15.4] & 14.9 [13.9, 15.9] & 13.1 [12.1, 14.1] \\
\midrule
\multicolumn{7}{@{}l}{\textit{Cursor, velocity $R^2$}} \\
Singer-Clark & T15 & 0.79 [0.77, 0.81] & 0.91 [0.90, 0.91] & 0.89 [0.88, 0.90] & 0.92 [0.91, 0.92] & 0.93 [0.92, 0.93] \\
Wilson & T5 & 0.64 [0.61, 0.66] & 0.59 [0.57, 0.62] & 0.56 [0.54, 0.58] & 0.61 [0.59, 0.64] & 0.62 [0.59, 0.64] \\
Karpowicz & T11 & 0.80 [0.64, 0.88] & 0.74 [0.63, 0.79] & 0.58 [0.39, 0.66] & 0.75 [0.60, 0.83] & 0.71 [0.55, 0.80] \\
\multicolumn{2}{@{}l}{\textit{Weighted mean}} & 0.64 [0.62, 0.67] & 0.60 [0.58, 0.62] & 0.57 [0.55, 0.59] & 0.62 [0.60, 0.65] & 0.63 [0.60, 0.65] \\
\bottomrule
\end{tabular}%
}
\end{table}

\begin{table}[!htbp]
\caption{Paired differences between regimes on the modality means (final checkpoint, with 95\% bootstrap intervals; error rates in points, negative favours the first regime; cursor in $R^2$, positive favours the first regime).}
\label{tab:paired}
\tablebox{%
\begin{tabular}{l cccc}
\toprule
\textbf{Comparison} & \textbf{Speech} & \textbf{Handwriting} & \textbf{Typing} & \textbf{Cursor $R^2$} \\
\midrule
Within-mod.\ $-$ Single & $-1.4$ [$-1.7$, $-1.1$] & $-1.8$ [$-2.1$, $-1.4$] & $-2.1$ [$-2.6$, $-1.5$] & $-0.042$ [$-0.051$, $-0.032$] \\
All-mod.\ $-$ Within-mod. & $+1.2$ [$+0.9$, $+1.5$] & $+1.5$ [$+1.1$, $+1.8$] & $-1.1$ [$-1.6$, $-0.5$] & $-0.029$ [$-0.041$, $-0.018$] \\
Fine-tuned from Within $-$ Within-mod. & $-1.1$ [$-1.3$, $-0.8$] & $-0.1$ [$-0.3$, $+0.1$] & $-0.6$ [$-0.9$, $-0.2$] & $+0.022$ [$+0.015$, $+0.030$] \\
Fine-tuned from All $-$ from Within & $+0.6$ [$+0.3$, $+0.9$] & $-0.4$ [$-0.7$, $-0.1$] & $-1.8$ [$-2.3$, $-1.3$] & $+0.005$ [$-0.006$, $+0.015$] \\
Best fine-tuned $-$ Single & $-2.4$ [$-2.8$, $-2.1$] & $-2.3$ [$-2.6$, $-1.9$] & $-4.4$ [$-5.1$, $-3.7$] & $-0.014$ [$-0.024$, $-0.005$] \\
\bottomrule
\end{tabular}%
}
\end{table}

\paragraph{Comparison with published results.}
To our knowledge our validation splits match those of the published comparators (Section~\ref{sec:data_appendix}), so on these splits CorticAll's mean error is numerically lower on seven of the eight source datasets. To indicate how robust each comparison is to the composition of the validation set, Table~\ref{tab:sota} shows whether the published value falls inside CorticAll's 95\% bootstrap interval. This is an approximate check, because published values come without per-trial predictions and a paired comparison is not possible. With the best regime, the published value lies above the interval for Kunz~T12 and T15, Jude speech, Wairagkar, Fan, and both Jude typing datasets, inside it for Card and Willett speech, and below it for Willett~T5 handwriting. Because the best regime is chosen per dataset, the table also lists the two fine-tuned regimes separately.

\begin{table}[!htbp]
\caption{CorticAll against published values (final checkpoint, 95\% interval). \cmark: published value above the interval (CorticAll better); \xmark: below it (comparator better); $\sim$: inside it.}
\label{tab:sota}
\tablebox{%
\begin{tabular}{l c lc lc lc}
\toprule
\textbf{Dataset} & \textbf{Published} & \multicolumn{2}{c}{\textbf{Best regime}} & \multicolumn{2}{c}{\textbf{Fine-tuned from Within}} & \multicolumn{2}{c}{\textbf{Fine-tuned from All}} \\
\midrule
Card T15 & 7.1 & 7.0 [6.6, 7.5] & $\sim$ & 7.0 [6.6, 7.5] & $\sim$ & 7.6 [7.1, 8.1] & \xmark \\
Willett T12 & 14.4 & 13.7 [12.9, 14.5] & $\sim$ & 13.7 [12.9, 14.5] & $\sim$ & 14.9 [14.1, 15.7] & $\sim$ \\
Kunz T12 & 18.1 & 13.9 [11.2, 16.9] & \cmark & 17.6 [14.1, 21.3] & $\sim$ & 13.9 [11.2, 16.9] & \cmark \\
Kunz T15 & 17.9 & 13.6 [9.9, 17.8] & \cmark & 13.6 [9.9, 17.8] & \cmark & 15.6 [11.5, 19.8] & $\sim$ \\
Jude T17 speech & 34.0 & 25.0 [21.8, 28.1] & \cmark & 25.5 [22.1, 28.9] & \cmark & 25.6 [22.7, 28.5] & \cmark \\
Wairagkar T15 & 7.0 & 3.8 [2.9, 4.8] & \cmark & 4.1 [3.0, 5.2] & \cmark & 4.2 [3.1, 5.4] & \cmark \\
Willett T5 handwriting & 5.4 & 7.1 [6.1, 8.6] & \xmark & 7.2 [6.2, 8.7] & \xmark & 7.2 [6.1, 8.7] & \xmark \\
Fan T5 handwriting & 19.2 & 14.9 [13.8, 16.0] & \cmark & 15.8 [14.5, 17.1] & \cmark & 14.9 [13.8, 16.0] & \cmark \\
Jude T17 typing & 27.9 & 23.0 [21.1, 25.0] & \cmark & 25.3 [23.5, 27.2] & \cmark & 23.0 [21.1, 25.0] & \cmark \\
Jude T18 typing & 8.1 & 4.7 [3.8, 5.5] & \cmark & 6.0 [5.1, 7.0] & \cmark & 4.7 [3.8, 5.5] & \cmark \\
\bottomrule
\end{tabular}%
}
\end{table}

\begin{table}[!htbp]
\caption{Results at the best validation checkpoint of each run, as in the original submission apart from the Kunz~T17 single-dataset entry (columns as in Table~\ref{tab:results}). These values are optimistic because the checkpoint is selected on the reported split. $^{\dagger}$Trained without input augmentation to stabilise training.}
\label{tab:results_best}
\tablebox{%
\begin{tabular}{ll rrr rr}
\toprule
 & & \multicolumn{3}{c}{\textbf{From scratch}} & \multicolumn{2}{c}{\textbf{In-pool fine-tuned from}} \\
\cmidrule(lr){3-5}\cmidrule(lr){6-7}
\textbf{Dataset} & \textbf{Subj.} & Single & Within-mod. & All-mod. & Within-mod. & All-mod. \\
\midrule
\multicolumn{7}{@{}l}{\textit{Speech, PER (\%)}} \\
Card & T15 & 8.5\,{\scriptsize$\pm$\,0.5} & 7.9\,{\scriptsize$\pm$\,0.1} & 9.0\,{\scriptsize$\pm$\,1.1} & {6.9}\,{\scriptsize$\pm$\,0.3} & 7.5\,{\scriptsize$\pm$\,0.6} \\
Willett & T12 & 14.5\,{\scriptsize$\pm$\,0.4} & 14.6\,{\scriptsize$\pm$\,0.5} & 16.5\,{\scriptsize$\pm$\,1.6} & {13.7}\,{\scriptsize$\pm$\,0.3} & 14.8\,{\scriptsize$\pm$\,0.4} \\
Kunz & T12 & 24.8\,{\scriptsize$\pm$\,1.4} & 16.6\,{\scriptsize$\pm$\,1.1} & 16.4\,{\scriptsize$\pm$\,1.1} & 14.6\,{\scriptsize$\pm$\,1.2} & {11.8}\,{\scriptsize$\pm$\,0.6} \\
Kunz & T15 & 22.5\,{\scriptsize$\pm$\,4.7} & 17.7\,{\scriptsize$\pm$\,1.3} & 16.6\,{\scriptsize$\pm$\,2.4} & {11.4}\,{\scriptsize$\pm$\,0.8} & 12.4\,{\scriptsize$\pm$\,3.5} \\
Kunz & T16 & 23.0\,{\scriptsize$\pm$\,1.8} & 32.6\,{\scriptsize$\pm$\,3.3} & 23.6\,{\scriptsize$\pm$\,2.2} & 24.0\,{\scriptsize$\pm$\,1.4} & {20.1}\,{\scriptsize$\pm$\,3.3} \\
Kunz & T17 & 32.1\,{\scriptsize$\pm$\,5.9}$^{\dagger}$ & 32.4\,{\scriptsize$\pm$\,0.5} & 33.2\,{\scriptsize$\pm$\,1.0} & {27.8}\,{\scriptsize$\pm$\,1.3} & 28.5\,{\scriptsize$\pm$\,0.7} \\
Jude & T17 & 33.9\,{\scriptsize$\pm$\,1.3} & 25.4\,{\scriptsize$\pm$\,1.4} & 26.3\,{\scriptsize$\pm$\,4.2} & {23.7}\,{\scriptsize$\pm$\,0.6} & 23.9\,{\scriptsize$\pm$\,2.0} \\
Wairagkar & T15 & 11.2\,{\scriptsize$\pm$\,0.8} & 3.8\,{\scriptsize$\pm$\,0.1} & 4.2\,{\scriptsize$\pm$\,1.2} & 3.1\,{\scriptsize$\pm$\,0.4} & {3.0}\,{\scriptsize$\pm$\,0.6} \\
\multicolumn{2}{@{}l}{\textit{Weighted mean}} & \textit{13.7}\,{\scriptsize$\pm$\,0.6} & \textit{12.8}\,{\scriptsize$\pm$\,0.3} & \textit{13.8}\,{\scriptsize$\pm$\,1.2} & {\textit{11.3}}\,{\scriptsize$\pm$\,0.1} & \textit{11.8}\,{\scriptsize$\pm$\,0.6} \\
\midrule
\multicolumn{7}{@{}l}{\textit{Handwriting, CER (\%)}} \\
Willett & T5 & 8.1\,{\scriptsize$\pm$\,0.4} & 7.1\,{\scriptsize$\pm$\,0.6} & 7.8\,{\scriptsize$\pm$\,0.3} & 7.1\,{\scriptsize$\pm$\,0.4} & 6.9\,{\scriptsize$\pm$\,0.1} \\
Fan & T5 & 17.2\,{\scriptsize$\pm$\,2.2} & 15.7\,{\scriptsize$\pm$\,0.9} & 17.5\,{\scriptsize$\pm$\,2.1} & 15.2\,{\scriptsize$\pm$\,0.7} & {13.7}\,{\scriptsize$\pm$\,1.2} \\
Jude & T18 & 8.5\,{\scriptsize$\pm$\,1.5} & 2.4\,{\scriptsize$\pm$\,0.7} & 3.7\,{\scriptsize$\pm$\,0.7} & 1.9\,{\scriptsize$\pm$\,0.1} & {1.8}\,{\scriptsize$\pm$\,0.2} \\
\multicolumn{2}{@{}l}{\textit{Weighted mean}} & \textit{12.2}\,{\scriptsize$\pm$\,1.1} & \textit{10.7}\,{\scriptsize$\pm$\,0.7} & \textit{11.8}\,{\scriptsize$\pm$\,0.9} & \textit{10.4}\,{\scriptsize$\pm$\,0.5} & {\textit{9.6}}\,{\scriptsize$\pm$\,0.5} \\
\midrule
\multicolumn{7}{@{}l}{\textit{Typing, CER (\%)}} \\
Jude & T17 & 29.7\,{\scriptsize$\pm$\,0.8} & 25.6\,{\scriptsize$\pm$\,1.2} & 23.0\,{\scriptsize$\pm$\,3.7} & 24.8\,{\scriptsize$\pm$\,0.5} & {21.7}\,{\scriptsize$\pm$\,2.8} \\
Jude & T18 & 6.4\,{\scriptsize$\pm$\,0.3} & 6.2\,{\scriptsize$\pm$\,0.2} & 5.4\,{\scriptsize$\pm$\,0.5} & 5.7\,{\scriptsize$\pm$\,0.1} & {4.5}\,{\scriptsize$\pm$\,0.4} \\
\multicolumn{2}{@{}l}{\textit{Weighted mean}} & \textit{17.1}\,{\scriptsize$\pm$\,0.6} & \textit{15.1}\,{\scriptsize$\pm$\,0.5} & \textit{13.5}\,{\scriptsize$\pm$\,1.9} & \textit{14.5}\,{\scriptsize$\pm$\,0.3} & {\textit{12.4}}\,{\scriptsize$\pm$\,1.5} \\
\midrule
\multicolumn{7}{@{}l}{\textit{Cursor, velocity $R^2$ (higher is better)}} \\
Singer-Clark & T15 & 0.80\,{\scriptsize$\pm$\,0.098} & 0.90\,{\scriptsize$\pm$\,0.006} & 0.89\,{\scriptsize$\pm$\,0.008} & 0.92\,{\scriptsize$\pm$\,0.004} & {0.93}\,{\scriptsize$\pm$\,0.010} \\
Wilson & T5 & {0.66}\,{\scriptsize$\pm$\,0.009} & 0.62\,{\scriptsize$\pm$\,0.022} & 0.62\,{\scriptsize$\pm$\,0.005} & 0.64\,{\scriptsize$\pm$\,0.007} & 0.64\,{\scriptsize$\pm$\,0.003} \\
Karpowicz & T11 & {0.83}\,{\scriptsize$\pm$\,0.005} & 0.73\,{\scriptsize$\pm$\,0.023} & 0.64\,{\scriptsize$\pm$\,0.102} & 0.78\,{\scriptsize$\pm$\,0.021} & 0.76\,{\scriptsize$\pm$\,0.027} \\
\multicolumn{2}{@{}l}{\textit{Weighted mean}} & {\textit{0.66}}\,{\scriptsize$\pm$\,0.009} & \textit{0.63}\,{\scriptsize$\pm$\,0.021} & \textit{0.63}\,{\scriptsize$\pm$\,0.005} & \textit{0.65}\,{\scriptsize$\pm$\,0.007} & \textit{0.65}\,{\scriptsize$\pm$\,0.003} \\
\bottomrule
\end{tabular}%
}
\end{table}

\subsection{Internal baselines for datasets without a published comparator}
\label{app:baselines}

Three discrete datasets have no published result under our evaluation conditions. As a reference we use the BiT-style front-end of the ablations in Section~\ref{sec:ablations}, in the two regimes that match CorticAll's: trained from scratch on the single dataset, and fine-tuned from an all-modality model with the same front-end (Table~\ref{tab:baselines}). The better of the two baseline values is the reference shown in Table~\ref{tab:results}. This is an internal baseline with one seed, scored like Table~\ref{tab:results}; it is not a published result and does not include the self-supervised pretraining of the original BIT. CorticAll is better on Kunz~T16 in both regimes. On Kunz~T17 the two are close from scratch and CorticAll is lower after fine-tuning, within the bootstrap interval. On Jude~T18 handwriting, with 24 validation trials, CorticAll is better from scratch and the two tie after fine-tuning. We do not report baselines for cursor control: its targets are the decoded trajectories of the source studies, so such a comparison would only measure how closely each model imitates those decoders.

\begin{table}[!htbp]
\caption{Internal baseline with a dataset-specific linear front-end (one seed) against CorticAll (mean $\pm$ SD across seeds) in matching regimes, error rates in \%. Fine-tuned: from an all-modality model. Difference: paired bootstrap between the fine-tuned seed-42 runs, positive favours CorticAll. $^{\dagger}$Trained without input augmentation.}
\label{tab:baselines}
\tablebox{%
\begin{tabular}{ll cc cc l}
\toprule
 & & \multicolumn{2}{c}{\textbf{From scratch}} & \multicolumn{2}{c}{\textbf{Fine-tuned}} & \\
\cmidrule(lr){3-4}\cmidrule(lr){5-6}
\textbf{Dataset} & \textbf{Metric} & Baseline & CorticAll & Baseline & CorticAll & \textbf{Fine-tuned difference [95\% interval]} \\
\midrule
Kunz T16 & PER & 66.2 & \textbf{24.2}\,{\scriptsize$\pm$\,2.1} & 25.4 & \textbf{21.8}\,{\scriptsize$\pm$\,2.8} & $+6.4$ [$+1.7$, $+10.9$] \\
Kunz T17 & PER & \textbf{34.6} & 35.9\,{\scriptsize$\pm$\,7.5}$^{\dagger}$ & 37.4 & \textbf{31.9}\,{\scriptsize$\pm$\,1.4} & $+4.0$ [$-1.1$, $+9.3$] \\
Jude T18 handwriting & CER & 14.7 & \textbf{9.1}\,{\scriptsize$\pm$\,1.3} & \textbf{2.0} & 2.3\,{\scriptsize$\pm$\,0.2} & $-0.3$ [$-1.6$, $+0.9$] \\
\bottomrule
\end{tabular}%
}
\end{table}

\subsection{Modality interactions}
\label{app:multimodal}

This section supports the multimodal results of Section~\ref{sec:results}: how the modalities differ, interactions in models co-trained on subsets of modalities, the regularisation of small datasets, and gradient alignment and loss weights.

\paragraph{Modality characteristics.}
The four modalities differ in effector, in the cortical areas that carry most information, in output vocabulary, in the amount of data, and in their temporal statistics (Table~\ref{tab:modalities}). Speech supplies four to five times more data than either written modality. Handwriting and typing trials are about three times longer than speech trials, and their output units are spaced four to five times further apart in time, since every letter is written or typed individually. Cursor control is decoded from hand-knob arrays for T5 and T11 but from speech-motor arrays for T15.

\begin{table}[!htbp]
\caption{Characteristics of the four modalities in the pooled corpus (hours from Table~\ref{tab:datasets}). Time between output units: median gap between consecutive CTC emissions of the model, in 80\,ms frames.}
\label{tab:modalities}
\tablebox{%
\begin{tabular}{l llll}
\toprule
 & \textbf{Speech} & \textbf{Handwriting} & \textbf{Typing} & \textbf{Cursor} \\
\midrule
Attempted behaviour & Speech & Handwriting & Bimanual typing & 2-D cursor control \\
Main arrays & 6v, 55b, M1 & 6d & 6d (and 6v for T17) & 6d; 6v, 55b, M1 for T15 \\
Participants / datasets & 4 / 8 & 2 / 3 & 2 / 2 & 3 / 3 \\
Recorded hours & $\approx$92 & $\approx$22 & $\approx$18 & $\approx$41 \\
Median trial duration & 13.7\,s & 39.2\,s & 41.0\,s & -- \\
Median words per trial & 6 & 8 & 6 & -- \\
Time between output units & 3 frames & 11 frames & 15 frames & -- \\
Output & 41 phonemes (CTC) & 32 characters (CTC) & 31 characters (CTC) & 2-D velocity \\
\bottomrule
\end{tabular}%
}
\end{table}

\paragraph{Co-training on subsets of modalities.}
We trained CorticAll from scratch on each pair of the discrete modalities, with otherwise identical settings, and compare each model at its final checkpoint with the within-modality models of its target modality and with the all-modality models (Table~\ref{tab:cotraining}). Each co-trained model is a single run compared with the mean of three reference seeds, so the intervals reflect the validation trials but not seed variation. Co-training with speech lowered typing error by $1.7$ points, most for the participant common to both modalities (Jude~T17 typing $-2.5$ [$-3.8$, $-1.2$]), and lowered handwriting error slightly ($-0.6$, mostly Fan~T5). Handwriting and typing were close to neutral for each other overall, although typing raised T18 handwriting error by $1.6$ points [$0.4$, $3.0$]. Speech was unchanged by handwriting and slightly worse with typing ($+0.5$): it improved on the smallest dataset with either partner (Kunz~T16 $-8.2$ and $-5.2$) but worsened on Kunz~T12 when co-trained with typing ($+5.4$ [$2.3$, $8.5$]), an effect that is absent from the all-modality models and that we cannot explain. Against the all-modality models, handwriting was better in both pair models that contain it ($-1.3$ and $-2.1$), mostly for T5, the participant who also contributes the largest cursor dataset. Because these comparisons remove cursor together with another modality, they do not isolate the role of cursor data.

\begin{table}[!htbp]
\caption{Models co-trained on pairs of modalities (final checkpoint). $\Delta$ in PER/CER points against the three-seed mean of the reference, with 95\% paired bootstrap interval; negative means the co-trained model is better.}
\label{tab:cotraining}
\tablebox{%
\begin{tabular}{l cccc}
\toprule
\textbf{Training set} & \textbf{Speech vs.\ within} & \textbf{Handwriting vs.\ within} & \textbf{Typing vs.\ within} & \textbf{Handwriting vs.\ all four} \\
\midrule
Speech + handwriting & $-0.1$ [$-0.4$, $+0.2$] & $-0.6$ [$-1.0$, $-0.2$] & -- & $-2.1$ [$-2.5$, $-1.7$] \\
Speech + typing & $+0.5$ [$+0.1$, $+0.9$] & -- & $-1.7$ [$-2.3$, $-1.0$] & -- \\
Handwriting + typing & -- & $+0.2$ [$-0.2$, $+0.5$] & $-0.3$ [$-1.0$, $+0.4$] & $-1.3$ [$-1.7$, $-0.9$] \\
\bottomrule
\end{tabular}%
}
\end{table}

\paragraph{Regularisation of small datasets.}
On Kunz~T16, speech-only training shows classical overfitting (Table~\ref{tab:regulariser}): validation error reaches its minimum around epoch 185 and rises by $5.4$ points thereafter in every seed, while training PER falls to $1.9\%$. With all four modalities, the minimum moves to around epoch 400, training PER stays at $8.7\%$, and the subsequent rise is limited to $1.6$ points, with non-overlapping seed ranges. Kunz~T15 shows the same pattern more weakly. Kunz~T12 does not overfit in either regime, plausibly because the same participant's Willett data are present in both. Larger datasets do not benefit: Jude~T17 fits its training data less tightly in the multimodal model, and Kunz~T17 drifts late in training, mainly in one seed.

\begin{table}[!htbp]
\caption{Training dynamics of small speech datasets (mean [range] over three seeds). Degradation: final minus smoothed minimum of the validation PER logged during training. Training PER at the final checkpoint.}
\label{tab:regulariser}
\tablebox{%
\begin{tabular}{ll ccc}
\toprule
\textbf{Dataset (training trials)} & \textbf{Regime} & \textbf{Epoch of minimum} & \textbf{Degradation (points)} & \textbf{Training PER (\%)} \\
\midrule
Kunz T16 (365) & Speech only & 185 [146, 246] & $+5.4$ [$+4.8$, $+6.0$] & 1.9 \\
 & All modalities & 402 [302, 585] & $+1.6$ [$+0.7$, $+2.3$] & 8.7 \\
Kunz T12 (400) & Speech only & 626 [584, 681] & $+0.5$ [$+0.2$, $+0.7$] & 0.0 \\
 & All modalities & 688 [494, 789] & $+0.5$ [$+0.1$, $+1.4$] & 0.4 \\
Kunz T15 (615) & Speech only & 373 [342, 412] & $+2.3$ [$+1.1$, $+3.0$] & 0.4 \\
 & All modalities & 605 [545, 688] & $+1.1$ [$+0.5$, $+1.6$] & 3.3 \\
Kunz T17 (784) & Speech only & 359 [76, 595] & $+1.2$ [$+0.5$, $+2.0$] & 2.0 \\
 & All modalities & 264 [227, 301] & $+2.6$ [$+1.1$, $+4.2$] & 5.8 \\
Jude T17 (4{,}070) & Speech only & 699 [591, 794] & $+0.2$ [$+0.0$, $+0.4$] & 1.0 \\
 & All modalities & 653 [633, 682] & $+0.4$ [$+0.2$, $+0.6$] & 7.9 \\
\bottomrule
\end{tabular}%
}
\end{table}

\paragraph{Gradient alignment and loss weights.}
We computed per-dataset gradients of each head's training loss with respect to the shared parameters (Channel Tokeniser, per-channel temporal block, Channel Mixer, and Temporal Transformer; channel embeddings and heads excluded) from 30 batches of 8 training trials per dataset, and report cosines between the mean gradients of pairs of datasets. We use checkpoints saved near epochs 200, 300, 400, 500, and 600 of the three all-modality runs. All six modality pairs were positively aligned at epochs 200 to 300 ($+0.08$ to $+0.21$). From epoch 400 the cosines stayed within about $\pm0.08$, the most negative being speech and cursor at $-0.08$ around epoch 600, with no sustained conflict (Figure~\ref{fig:multimodal}c). As a positive control, gradients of datasets from the same modality were more aligned than those from different modalities at every checkpoint up to epoch 600. At the final checkpoints this control fails, because most datasets are fit and batch noise dominates, so we draw no conclusions from them. Our loss normalisation divides each head's loss by a running average of its magnitude, which assigns larger weights to modalities whose losses become small. At the end of training this weighted handwriting $1.4$ to $3.0$ times and typing $0.7$ to $1.8$ times as much as speech, depending on the seed. These weights were not tuned, and the balance between modalities is a natural target for future work.

\subsection{Transfer to unseen participants}
\label{app:transfer}

\paragraph{Protocol and recipe.}
For each of the four speech participants we train one speech-only base model on the datasets of the other three with the regime-2 recipe (one seed), and use its checkpoint with the best mean validation PER over the datasets of its pool, which never include the held-out participant. The held-out participant's channel embeddings are initialised from $\mathcal{N}(0,1)$. We compared eight ways of fine-tuning these bases on the four Kunz datasets (Table~\ref{tab:recipes}) and fixed the scheme with the lowest mean PER before any data-efficiency run: 50 epochs in which only the new embeddings are trained (learning rate $3\times10^{-3}$), followed by 750 epochs in which all parameters are trained with a fresh optimiser ($3\times10^{-3}$ for the embeddings, $10^{-4}$ for the rest). Card, Willett, Jude, and Wairagkar informed no choice. The higher embedding learning rate is the largest lever (D against C: better on all four datasets), which mirrors the unit-identification schedules of POSSM and MOJO \citep{possm, mojo}. Two seeds differ by about 2 PER on average for the better schemes, so smaller differences between schemes are not resolved. In a later sensitivity analysis, raising the learning rate of the remaining parameters to $3\times10^{-4}$ in the second phase improved the selected scheme in all 18 paired runs at 120 and 240 minutes of target data, by $0.9$ to $2.7$ PER, and at full data on the seven datasets other than Card (by $1.1$ to $3.1$ PER, and by $7.1$ on Kunz~T15). Against training from scratch its differences have the same sign as those of the selected scheme on every dataset, so no conclusion changes, and we keep the pre-specified scheme in the main text.

\begin{table}[!htbp]
\caption{LOPO fine-tuning schemes on the Kunz datasets (final-epoch validation PER in \% logged during training, mean of two seeds; from scratch: three seeds, Kunz~T17 without input augmentation).}
\label{tab:recipes}
\tablebox{%
\begin{tabular}{l l l l c cccc c}
\toprule
 & \textbf{Trained parameters} & \textbf{Trainable} & \textbf{Learning rate} & \textbf{Epochs} & \textbf{T12} & \textbf{T15} & \textbf{T16} & \textbf{T17} & \textbf{Mean} \\
\midrule
A & New channel embeddings & 8--33k & $3\times10^{-3}$ & 200 & 91.4 & 73.4 & 78.5 & 51.2 & 73.6 \\
G & A + mixer queries and input projection & $\approx$0.08M & emb.\ $3\times10^{-3}$, rest $10^{-4}$ & 800 & 73.0 & 39.0 & 52.7 & 35.4 & 50.0 \\
H & G + mixer output projection & $\approx$0.47M & emb.\ $3\times10^{-3}$, rest $10^{-4}$ & 800 & 58.1 & 26.8 & 28.2 & 34.1 & 36.8 \\
B & A + whole spatial front-end & $\approx$1.3M & emb.\ $3\times10^{-3}$, rest $10^{-4}$ & 800 & 48.2 & 25.0 & 30.7 & 32.7 & 34.2 \\
C & All & $\approx$14.1M & $10^{-4}$ & 800 & 51.1 & 43.3 & 38.8 & 34.2 & 41.9 \\
D & All & $\approx$14.1M & emb.\ $3\times10^{-3}$, rest $10^{-4}$ & 800 & 38.6 & 32.6 & 35.0 & 31.6 & 34.5 \\
E & A for 50 epochs, then D (selected) & $\approx$14.1M & as A, then as D & 50 + 750 & 34.4 & 30.1 & 32.4 & 32.9 & 32.4 \\
F & All & $\approx$14.1M & $3\times10^{-4}$ & 800 & 42.2 & 32.7 & 37.3 & 33.6 & 36.4 \\
\midrule
 & From scratch & $\approx$14.1M & $3\times10^{-4}$ & 800 & 26.9 & 27.1 & 24.2 & 35.9 & -- \\
\bottomrule
\end{tabular}%
}
\end{table}

\paragraph{Zero-shot and embeddings-only diagnostics.}
Each base was evaluated on its held-out participant with random or mean channel embeddings and nothing trained. A PER below 100\% is not evidence of decoding here: the outputs are fluent, English-like phoneme strings whose length tracks the trial, and most matching phonemes are word-boundary tokens. We therefore add three controls (Table~\ref{tab:zeroshot}): the PER when each prediction is scored against the references of the ten trials closest in length (length-matched shuffle), the fraction of trials whose prediction is closest to its own reference among all distinct references (identification), and the PER of the single best constant output. Zero-shot predictions are unchanged by the shuffle, identify trials at chance, and score worse than repeating a single fixed sentence for every trial (best constant output). After 50 epochs of embeddings-only training, decoding is weak but genuine on Card and Wairagkar ($66.6$ and $66.7\%$ PER, $16$ and $18\%$ of trials identified) and on the seven-word Kunz~T17 set ($60.7\%$, $25$ to $28\%$ identified against $14\%$ chance). Elsewhere it remains at chance, and on Kunz~T12 and Jude the output collapses to a few sequences of two to three phonemes.

\begin{table}[!htbp]
\caption{Zero-shot evaluation of the LOPO bases with the mean channel embedding (PER in \%).}
\label{tab:zeroshot}
\tablebox{%
\begin{tabular}{l cccc}
\toprule
\textbf{Dataset} & \textbf{Zero-shot PER} & \textbf{Length-matched shuffle} & \textbf{Identification (chance)} & \textbf{Best constant output} \\
\midrule
Card (T15) & 83.2 & 83.4 & 0.2\% (0.1\%) & 75.2 \\
Wairagkar (T15) & 84.7 & 84.5 & 2.2\% (1.1\%) & 72.2 \\
Kunz T15 & 83.8 & 83.8 & 6.0\% (2.0\%) & 70.7 \\
Willett (T12) & 79.8 & 79.8 & 0.1\% (0.1\%) & 76.1 \\
Kunz T12 & 85.0 & 86.6 & 4.0\% (1.0\%) & 72.5 \\
Kunz T16 & 82.4 & 82.1 & 0.0\% (2.1\%) & 70.7 \\
Jude (T17) & 79.3 & 79.3 & 2.5\% (1.9\%) & 77.0 \\
Kunz T17 & 195.0 & 194.6 & 14.1\% (14.3\%) & 64.0 \\
\bottomrule
\end{tabular}%
}
\end{table}

\paragraph{Data-efficiency protocol and statistics.}
For the largest dataset of three participants (Card, T15; Willett, T12; Jude, T17), we draw nested training subsets of 5, 15, 30, 60, 120, 240, and 480 minutes. Trials are drawn round-robin across recording days, so every subset from 30 minutes covers all days and each larger subset contains the smaller ones. All regimes use the same subset for a given seed, train for 800 epochs, and are scored on the full validation split; the points in Figure~\ref{fig:transfer} at 5 to 480 minutes are final-epoch validation PER as logged during training. We use three seeds up to 240 minutes and one seed at 480 minutes and at full data. Per-session normalisation statistics are computed from all trials of a session and thus use unlabelled data beyond the subset, equally for every regime. Table~\ref{tab:lopo_delta} lists the paired differences plotted in Figure~\ref{fig:transfer}d, together with those of front-end-only fine-tuning. Freezing the Temporal Transformer is preferable only at small budgets on T15; elsewhere fine-tuning all parameters is better, increasingly so with more data. Where pretraining helps it also stabilises training: with 120 minutes of Card data, from-scratch seeds span 17 PER and front-end-only fine-tuning $0.3$. Jude's validation split has 54 trials, 50 of them from one session, so we repeated the comparison on 359 held-out training trials from 12 sessions, which reproduces the ordering (at 120 minutes, fine-tuning minus scratch is $+4.1$ PER [$+2.2$, $+6.2$], worse in 11 of 12 sessions). Budgets are measured in minutes; because Willett's trials are short, a given budget holds about three times as many Willett as Card trials.

\begin{table}[!htbp]
\caption{LOPO fine-tuning minus training from scratch (PER points; negative favours pretraining). Same subset per seed, mean of per-seed differences up to 240 minutes; one seed at 480 minutes; full data is one fine-tuning seed against the three-seed from-scratch mean.}
\label{tab:lopo_delta}
\tablebox{%
\begin{tabular}{l cc cc cc}
\toprule
 & \multicolumn{2}{c}{\textbf{Card (T15)}} & \multicolumn{2}{c}{\textbf{Willett (T12)}} & \multicolumn{2}{c}{\textbf{Jude (T17)}} \\
\cmidrule(lr){2-3}\cmidrule(lr){4-5}\cmidrule(lr){6-7}
\textbf{Minutes} & All & Front-end & All & Front-end & All & Front-end \\
\midrule
30 & $-4.5$ & $-10.3$ & $+10.7$ & $+12.1$ & $+1.2$ & $+3.3$ \\
60 & $-14.3$ & $-20.2$ & $+4.6$ & $+8.8$ & $+2.9$ & $+7.4$ \\
120 & $-16.3$ & $-19.7$ & $0.0$ & $+4.4$ & $+2.2$ & $+7.1$ \\
240 & $-10.9$ & $-12.2$ & $+0.2$ & $+6.7$ & $-4.5$ & $-1.4$ \\
480 & $-4.8$ & $-3.1$ & $+3.1$ & $+10.4$ & $-6.1$ & $-0.9$ \\
Full & $+0.8$ & $+4.9$ & $+2.8$ & $+11.8$ & $-2.8$ & $+0.5$ \\
\bottomrule
\end{tabular}%
}
\end{table}

\paragraph{When does LOPO fine-tuning help?}
The benefit of a cross-participant initialisation follows the participant. With four participants the factors below are descriptive, but several candidate explanations can be ruled out. Dataset size does not explain it: Willett is the second-largest dataset and loses, and each participant's datasets agree in direction. Underfitting does not either: training from scratch reaches 0 to 1\% training PER at every budget and full fine-tuning at most a few percent, so the regimes differ in how they generalise rather than in how well they fit. Phoneme statistics do not: a phoneme-bigram model fit on the references of each base's pool predicts the large targets' references almost as well as one fit on the targets themselves ($3.36$ vs.\ $3.34$ bits per phoneme for Card, $3.50$ vs.\ $3.44$ for Willett, $3.36$ vs.\ $3.32$ for Jude). What remains is a description. Pretraining helps most where training from scratch generalises worst per minute of data: at 60 minutes, training from scratch reaches $71\%$ PER on Card, $66\%$ on Jude, and $48\%$ on Willett, and fine-tuning changes PER by $-14$, $+3$, and $+5$ in the same order. Card's data are spread over 45 recording days, so its 60-minute subset holds a median of 5 trials per day, against 24 for Willett and 29 for Jude. The bases also differ (Table~\ref{tab:pooling}, bottom): T15 contributes 65 to 81\% of the hours of every base that includes it, the T15-excluded base is the smallest but the only one not dominated by a single participant, and the T12-excluded base is the weakest on its own training datasets. With one base per participant we cannot separate these factors, and the crossover for T17 at about 4 hours remains unexplained. T16 is the most atypical participant, with a pontine stroke and residual dysarthric speech, one modelled 64-channel array, the smallest dataset, and the lowest shared variance in our latent analysis (Figure~\ref{fig:participant_dyso}).

\paragraph{Pooling control.}
To separate data from other participants from more data of the same participant, we trained from scratch on all speech datasets of one participant (Table~\ref{tab:pooling}, top). For the small T12 and T15 datasets, this alone matches or beats joint training with every participant (Kunz~T15 $11.7$ vs.\ $17.4$, Kunz~T12 $16.8$ vs.\ $16.8$, Wairagkar $3.4$ vs.\ $3.8$), so their gains under within-modality pooling in Table~\ref{tab:results} should not be attributed to cross-participant transfer. For T17 the reverse holds: joint training lowers Jude's PER to $25.0$, against $35.9$ with T17's own data and $32.2$ after LOPO fine-tuning. Data from other participants therefore helped this participant far more when shared during training than as an initialisation. In handwriting and typing each pool contains a single other participant, so the gains of Jude~T18 handwriting ($9.1$ to $2.3$) and of both typing datasets in Table~\ref{tab:results} come from another participant's data.

\begin{table}[!htbp]
\caption{Top: final-checkpoint PER (\%) for training from scratch on one dataset, on all speech datasets of the same participant (one seed), and on all speech participants jointly (three seeds), with LOPO fine-tuning for reference; the Kunz~T17 single-dataset run is trained without input augmentation. Bottom: composition of the LOPO bases.}
\label{tab:pooling}
\tablebox{%
\begin{tabular}{l ccccc}
\toprule
\textbf{Dataset} & \textbf{Single} & \textbf{Own participant pooled} & \textbf{All participants} & \textbf{LOPO fine-tuned} & \textbf{All $-$ own pooled} \\
\midrule
Card (T15) & 8.6 & 8.0 & 8.0 & 9.5 & $+0.0$ \\
Wairagkar (T15) & 12.7 & 3.4 & 3.8 & 8.3 & $+0.5$ \\
Kunz T15 & 27.0 & 11.7 & 17.4 & 30.4 & $+5.7$ \\
Willett (T12) & 14.6 & 14.0 & 14.8 & 17.3 & $+0.8$ \\
Kunz T12 & 26.9 & 16.8 & 16.8 & 34.7 & $-0.0$ \\
Jude (T17) & 35.0 & 35.9 & 25.0 & 32.2 & $-10.9$ \\
Kunz T17 & 35.9 & 38.3 & 32.1 & 33.5 & $-6.2$ \\
\bottomrule
\end{tabular}%
}

\vspace{4pt}
\tablebox{%
\begin{tabular}{l c c l}
\toprule
\textbf{Excluded participant} & \textbf{Training hours} & \textbf{Share T12 / T15 / T16 / T17} & \textbf{PER on large training datasets minus joint model} \\
\midrule
T12 & 59.7 & -- / 81\% / 1\% / 18\% & Card $+1.8$, Wairagkar $+2.0$, Jude $+4.6$ \\
T15 & 27.3 & 58\% / -- / 3\% / 39\% & Willett $+1.0$, Jude $+1.9$ \\
T16 & 74.9 & 21\% / 65\% / -- / 14\% & Card $+0.1$, Wairagkar $+0.2$, Willett $+0.1$, Jude $+1.1$ \\
T17 & 64.9 & 25\% / 74\% / 1\% / -- & Card $-0.2$, Wairagkar $+0.6$, Willett $-0.2$ \\
\bottomrule
\end{tabular}%
}
\end{table}

\subsection{Preliminary comparison with self-supervised pretraining}
\label{app:ssl}

During model development we ran a preliminary comparison of masked-reconstruction self-supervised pretraining (SSL) with supervised multi-dataset pretraining. Both arms used a predecessor of CorticAll whose per-channel temporal block applies self-attention over time instead of the final depthwise convolution ($\approx$14.8M parameters); the checkpoints have identical architectures apart from the SSL reconstruction decoder, which is discarded before fine-tuning. The SSL model was pretrained without labels on all 16 dataset--participant instantiations with a dual-target (spike count and spike-band power) masked-reconstruction objective, using time masking and 10\% channel masking, for 800 epochs. Each initialisation was then fine-tuned on Card with an identical recipe in which only the initialisation differed (Table~\ref{tab:ssl}). In the schedule-matched comparison of 400 fine-tuning epochs, SSL initialisation reached $11.5\%$ PER against $7.8\%$ for a supervised speech model that had never seen Card, a gap several times the seed-to-seed spread on this dataset ($\approx0.9$ points), and it did not improve on training from scratch at any point of training. A later SSL checkpoint with lower reconstruction loss gave no better initialisation, and initialising the all-modality supervised model from the SSL weights also lowered its accuracy. This comparison is limited: it uses one SSL recipe, one seed per arm, one data-rich target, an earlier architecture, and best validation values from the training logs, and it does not test low-data regimes or joint self-supervised and supervised objectives \citep{ndt, mojo}. It motivated our choice of supervised training but does not establish that supervision is preferable in general.

\begin{table}[!htbp]
\caption{Card validation PER (\%) by fine-tuning epoch for different initialisations (predecessor architecture; best value up to the given epoch, from training logs; one seed per arm). The two lower rows share a 400-epoch schedule; the three upper rows come from 800-epoch schedules and are not yet annealed at epoch 400. The third row is in-pool fine-tuning: its pretraining saw Card's labels.}
\label{tab:ssl}
\tablebox{%
\begin{tabular}{ll cccc}
\toprule
\textbf{Initialisation} & \textbf{Pretraining data} & \textbf{50} & \textbf{100} & \textbf{200} & \textbf{400} \\
\midrule
From scratch & -- & 12.9 & 10.5 & 9.5 & 8.5 \\
Supervised, all modalities & 16 instantiations, labelled & 9.3 & 8.9 & 8.6 & 7.9 \\
Supervised, speech, Card included & 8 speech datasets, labelled & 8.3 & 8.1 & 7.8 & 7.4 \\
\midrule
Supervised, speech, Card excluded & 7 speech datasets, labelled & 10.6 & 9.7 & 8.8 & 7.8 \\
Self-supervised & 16 instantiations, unlabelled & 15.6 & 13.4 & 12.2 & 11.5 \\
\bottomrule
\end{tabular}%
}
\end{table}

\subsection{Online use without retraining}
\label{app:streaming}

CorticAll is trained bidirectionally on full trials. To see how far the unchanged model can be used online, we simulated online decoding with the within-modality speech model (seed 42, final checkpoint) on the Card and Willett validation splits. As a trial unfolds, the model is re-run every 160\,ms on all the neural activity recorded since the start of the trial, first on the opening 160\,ms, then on the first 320\,ms, and so on until the whole trial has been seen, so that it never has access to activity that has not yet occurred. One such pass takes about 6\,ms on one H100 GPU, that is 3 to 4\% of real time. The pass over the complete trial reproduces the offline predictions on every trial. The numbers in this section are for a single seed and therefore differ slightly from the three-seed means in Table~\ref{tab:results}.

\paragraph{Revisable output.}
If earlier predictions may be updated as more context arrives, no accuracy is lost: the transcript at the end of the sentence is the offline transcript. Most of the output is stable early. Half of the output frames take their final label within $0.2$\,s (Card) and $0.5$\,s (Willett) of being decoded, 90\% within $2.7$ and $2.5$\,s, and 95\% within $5.4$ and $3.7$\,s.

\paragraph{Committed output.}
Alternatively, each output frame is fixed a set delay after it occurred and never revised; the committed frames of the whole trial are then collapsed and scored against the full reference (Table~\ref{tab:streaming}). On Willett, a delay of 2\,s is within $1.2$ points of the offline result. Card needs a longer delay. Its additional errors are mostly insertions ($16.1\%$ of the reference length at a 2\,s delay against $0.8\%$ offline), concentrated at the start of the trial: Card trials are long (median $17.8$\,s against $5.7$\,s for Willett) and begin with about 2\,s without speech (the first phoneme of the offline output occurs at a median of $2.2$\,s, against $0.1$\,s for Willett), during which the model emits phonemes that it corrects once the sentence is under way (Table~\ref{tab:streaming_examples}). Withholding output until 3\,s of signal are available lowers the Card PER at a 2\,s delay only to $21.9\%$, and encoding a sliding window of the last 8\,s instead of the whole trial so far leaves Willett unchanged and raises Card to $30.1\%$, so the model draws on long context for this dataset.

\begin{table}[!htbp]
\caption{Online use of the unchanged speech model (seed 42): PER (\%) when every output frame is committed a fixed delay after it occurred. Frames in the last part of a trial, for which no later signal exists, take their label from the complete trial. Fixed mixing weights: Channel Mixer weights computed from the preceding validation trials of the session and held fixed.}
\label{tab:streaming}
\tablebox{%
\begin{tabular}{l cc cc}
\toprule
 & \multicolumn{2}{c}{\textbf{Willett T12}} & \multicolumn{2}{c}{\textbf{Card T15}} \\
\cmidrule(lr){2-3}\cmidrule(lr){4-5}
\textbf{Commit delay} & As is & Fixed mixing weights & As is & Fixed mixing weights \\
\midrule
0.64 s & 24.8 & 23.5 & 53.4 & 50.8 \\
1 s & 19.1 & 18.4 & 40.1 & 37.5 \\
2 s & 15.4 & 15.3 & 26.0 & 23.9 \\
4 s & 14.4 & 14.4 & 13.2 & 12.6 \\
Complete trial (offline) & 14.2 & 14.3 & 7.7 & 7.7 \\
\bottomrule
\end{tabular}%
}
\end{table}

\begin{table}[!htbp]
\caption{Committed output at a 2\,s delay for one typical trial per dataset (duration near the dataset median and per-trial error closest to the corpus average); $|$ marks a word boundary. On Card the committed and offline outputs differ only at the start of the sentence; on Willett they are identical.}
\label{tab:streaming_examples}
\tablebox{%
\footnotesize
\begin{tabular}{ll}
\toprule
\multicolumn{2}{l}{\textit{Card T15: ``While my oldest was a year old.''}} \\
Reference & \texttt{W AY L | M AY | OW L D AH S T | W AA Z | AH | Y IH R | OW L D |} \\
Offline & \texttt{W AY L | M AY | OW L D ER S | W AA Z | AH | Y IH R | OW L D |} \\
Committed, 2 s & \texttt{D AY | HH AA W EH L | M AY | OW L D ER S | W AA Z | AH | Y IH R | OW L D |} \\
\midrule
\multicolumn{2}{l}{\textit{Willett T12: ``My favorite team is the Rangers.''}} \\
Reference & \texttt{M AY | F EY V ER IH T | T IY M | IH Z | DH AH | R EY N JH ER Z |} \\
Offline & \texttt{M AY | F EY V ER D | T EY M | IH Z | DH AH | R EY N JH ER |} \\
Committed, 2 s & \texttt{M AY | F EY V ER D | T EY M | IH Z | DH AH | R EY N JH ER |} \\
\bottomrule
\end{tabular}%
}
\end{table}

\paragraph{Other non-causal components and caveats.}
Computing the Channel Mixer weights from the preceding trials of the session and holding them fixed leaves the offline PER unchanged and slightly lowers PER at short delays (Table~\ref{tab:streaming}), so this component does not need the current trial. The stored features are normalised per session, so a deployment would need causal normalisation, which we did not test, and trial onsets were given. The model was not trained for online use; committing output early at the start of long trials is where a model trained for it should improve most.

\end{document}